\documentclass{article}
\usepackage{iclr2027_conference,times}

\usepackage{amsmath,amsfonts,bm}

\def\eqref#1{equation~\ref{#1}}

\def\1{\bm{1}}

\DeclareMathAlphabet{\mathsfit}{\encodingdefault}{\sfdefault}{m}{sl}
\SetMathAlphabet{\mathsfit}{bold}{\encodingdefault}{\sfdefault}{bx}{n}

\usepackage{hyperref}
\usepackage{url}
\usepackage{tabularx}
\usepackage{array}
\usepackage{booktabs}
\usepackage{graphicx}

\title{EVA-Reason: Learning Adaptive Evidence Acquisition for Neuroimaging Reasoning}

\author{%
  Mohammad H. Abbasi \quad Gustavo Chau Loo Kung \quad Ehsan Adeli\\
  Stanford University\\[4pt]
  \small
  \href{https://neuroqa.stanford.edu/evareason/}{Project Page}
  \quad$\vert$\quad
  \href{https://github.com/mhabbasiit/eva-reason}{Code on GitHub}
}

\iclrfinalcopy
\begin{document}

\maketitle

\begin{abstract}
Strong multimodal models often struggle to answer difficult neuroimaging questions directly from MRI. We show that these failures are not simply explained by a lack of predictive signal. On the same controlled task, an end-to-end CNN reaches 0.962 balanced
accuracy and a Qwen2.5-VL post-projector linear probe reaches 0.897, while
direct generation is at chance (0.333). Language-side fine-tuning with frozen
vision encoder/projector raises direct generation accuracy to 0.743, narrowing but not
closing the representation-to-generation gap. 
We examine whether explicit quantitative evidence can improve this reasoning bottleneck. We evaluate nine frontier and open-weight multimodal models on the same questions with and without access to quantitative measurement tools. On the hardest questions (L3, the most challenging reasoning level),
Tool-OFF accuracy ranges from 36.4\% to 56.4\%. Four frontier models
improve significantly with tools, reaching 75.6\% to 80.0\% L3 accuracy. Other models improve little or degrade, showing that tool access alone is insufficient. Motivated by these findings, we introduce \textbf{EVA-Reason}, a framework for learning adaptive
evidence acquisition in neuroimaging. We construct multi-step evidence-seeking
trajectories using Claude Sonnet 4.6 and Gemini 2.5 Pro, and use them to
fine-tune a 3B VLM; frontier comparators use the same interface zero-shot. We evaluate EVA-Reason on questions drawn from NeuroQA, organized into three reasoning levels. On the held-out test set, under normalized exact-match scoring, EVA-Reason achieves
96.4\% overall accuracy and 89.3\% L3 accuracy. Matched Qwen-3B controls show that access to quantitative evidence accounts for the gain over answer-only supervision (64.5/82.2\% overall/L3): a static control supplied upfront with a prespecified relevant-evidence set reaches 94.6/88.9\%. EVA-Reason reaches the same L3 accuracy without any prespecified mapping, selecting evidence autonomously; under supervision derived from the same teacher trajectories, its sequential variant exceeds a trained one-shot selector by 6.7 L3 points, and it transfers without retraining to question forms absent from training (71.3\% vs.\ 39.6\% for answer-only supervision). Under zero-shot exact match, EVA-Reason reaches 89.3\% L3 versus 80.0/79.6/79.1\% for Sonnet~5/Gemini~2.5 Pro/GPT-5.5; with three demonstrations and option-prefix scoring, the gaps to Sonnet~5 and GPT-5.5 are not significant. EVA-Reason requires no frontier-model calls at inference and runs locally on a single GPU.

\end{abstract}

\section{Introduction}

Recent vision-language models (VLMs) have substantially expanded the capabilities of multimodal AI, enabling models to jointly process images and language for tasks such as visual question answering, report generation, and multimodal reasoning. This progress has increasingly extended to medicine through generalist biomedical and domain-adapted models, including Med-PaLM M, LLaVA-Med, Med-Flamingo, BiomedCLIP, RadFM, M3D-LaMed, and MedGemma \citep{tu2023generalist,li2023llavamed,moor2023medflamingo,zhang2023biomedclip,wu2023radfm,bai2024m3d,sellergren2025medgemma}. Medical visual question answering benchmarks such as VQA-RAD, SLAKE, and PMC-VQA have further enabled systematic evaluation of models that connect visual observations with medical questions \citep{lau2018vqarad,liu2021slake,zhang2024pmcvqa}. However, most existing work focuses on 2D images, report-level generation, or questions that can be answered through relatively direct visual inspection, while complex reasoning over three-dimensional medical imaging remains less explored \citep{bai2024m3d,abbasi2026neuroqa}.

Brain MRI presents a demanding setting because many meaningful questions depend on quantitative relationships rather than a single conspicuous visual feature. Answering them may require comparing the size of a structure with a normative range, reasoning across multiple anatomical regions, distinguishing age-related variation from abnormality, or combining several quantitative findings. Automated segmentation methods, including neuroimaging-specific pipelines such as FreeSurfer and SynthSeg and general biomedical segmentation frameworks such as nnU-Net, provide a practical basis for deriving quantitative anatomical measurements from medical images \citep{fischl2002wholebrain,billot2023synthseg,isensee2021nnunet}. NeuroQA recently exposed the difficulty of this setting at scale by evaluating multimodal models on 3D brain MRI questions spanning anatomical, quantitative, and clinical reasoning \citep{abbasi2026neuroqa}. Yet an important question remains: when VLMs fail on such questions, is the necessary information missing from their visual representations, or is the model failing to use information that is already present?

We investigate this question through linear probing, which provides a simple test for whether task-relevant information remains accessible from intermediate representations without modifying the underlying model \citep{alain2016probes}. On a controlled neuroimaging task involving the same 279 subjects, labels, folds, and out-of-fold evaluation protocol, an end-to-end CNN achieves \textbf{0.962 balanced accuracy}. For Qwen2.5-VL \citep{bai2025qwen25vl}, a linear probe on the projected visual tokens reaches \textbf{0.897}, while the corresponding probe for MedGemma-4B-IT \citep{sellergren2025medgemma} reaches \textbf{0.965}. Yet direct generation from either model on the same task remains at chance (\textbf{0.333}). These results reveal a \emph{representation-to-generation gap}: substantial predictive information remains linearly accessible in the representation passed to the language model without being reliably reflected in its generated answer (see Appendix~\ref{app:visual_probe} for full probing details). 

On the same controlled task, providing five raw volumetric measurements upfront
substantially improves zero-shot balanced accuracy across three frontier models
(Appendix~\ref{app:visual_probe}). These findings motivate a complementary question: can a model
learn to request the quantitative evidence it needs during reasoning? Neuroimaging pipelines can provide structured measurements such as regional volumes, normalized quantities, and anatomical statistics that a model can inspect directly. More broadly, prior work on tool-augmented language models has shown that reasoning can be interleaved with external actions such as information retrieval and API calls \citep{yao2023react,schick2023toolformer,patil2023gorilla}. However, access to a tool is not sufficient by itself. A model must determine whether additional evidence is needed, which evidence to request, whether to continue acquiring evidence or answer, and how to integrate the returned information.

To study this problem directly, we evaluate nine multimodal models spanning frontier and open-weight systems under two conditions: answering without quantitative tools and answering with access to
quantitative measurement tools. On the hardest L3 questions, Tool-OFF accuracy ranges from \textbf{36.4\% to 56.4\%}. For models that reliably operate the evidence-acquisition loop, access to quantitative measurements increases accuracy to \textbf{75.6\%--80.0\%}, with gains of up to \textbf{36.4 percentage points}. Tool access, however, does not consistently improve performance. MedGemma-4B-IT, for example, achieves \textbf{40.9\% L3 accuracy} without tools but falls to \textbf{31.6\%} with tools; its answer rate also decreases from 99.9\% to 88.7\%, and it never reaches the predefined evidence-sufficiency condition on scorable L3 episodes. Notably, MedGemma's projected visual representation remains highly predictive in the probing analysis, showing that strong linear decodability does not by
itself imply effective tool-mediated reasoning. Together, these findings
distinguish three capabilities that are often conflated:
\textbf{retaining linearly decodable predictive visual information,
translating that information into an answer, and actively acquiring and
integrating additional evidence}. The contribution of this paper is the third capability, learning to acquire external quantitative measurements, rather than repairing the visual readout of the first two: removing the rendered MRI panels leaves EVA-Reason's L3 accuracy unchanged (Appendix~\ref{app:noimage}).

Motivated by this gap, we introduce \textbf{EVA-Reason}, a framework for learning adaptive evidence acquisition in neuroimaging. Rather than requiring a model to answer immediately, EVA-Reason learns a sequential process in which it can request quantitative measurements, inspect returned evidence, and decide whether to acquire additional evidence or provide a final answer. We construct multi-step evidence-seeking trajectories using Claude Sonnet 4.6 as the trajectory generator and Gemini 2.5 Pro as an LLM judge for candidate trajectory selection. These trajectories are used to train a 3B vision-language model to request and integrate quantitative evidence across multiple reasoning steps. At inference time, EVA-Reason operates independently and requires no frontier-model calls.

Our questions follow the NeuroQA design \citep{abbasi2026neuroqa}. We group them into three reasoning levels. L1 contains the most direct questions, L2 requires intermediate
reasoning, and L3 contains the most challenging questions, emphasizing
multi-step quantitative reasoning. On the frozen held-out test set, EVA-Reason achieves \textbf{96.4\% overall
accuracy and 89.3\% L3 accuracy}. On the same frozen test items and under the same task and tool-interface
protocol, Claude Sonnet 5 achieves 93.6\% overall and 80.0\% L3, Gemini 2.5 Pro 94.2\% and 79.6\%, and GPT-5.5 94.1\% and 79.1\%. With three tool-use demonstrations and option-prefix scoring, the gaps to Sonnet~5 and GPT-5.5 are not significant (Appendix~\ref{app:fewshot}); EVA-Reason reaches its accuracy zero-shot, locally, without frontier-model calls.

\textbf{Our contributions are threefold:}

\begin{enumerate}
\item We identify a \textbf{representation-to-generation gap} in neuroimaging
VLMs: predictive information remains strongly linearly accessible, and
supervised language-side adaptation substantially improves generation but
does not close the gap to the post-projector probe.

    \item We systematically study \textbf{quantitative evidence access} in neuroimaging reasoning, showing that measurement tools can substantially improve difficult reasoning for models that use them effectively, while tool availability alone is insufficient.

\item We introduce \textbf{EVA-Reason}, which trains a compact 3B VLM to select, request, and integrate quantitative neuroimaging evidence across multiple reasoning steps. It matches a static control supplied with a predefined question-to-evidence mapping while selecting evidence autonomously; under supervision derived from the same teacher trajectories, its sequential variant outperforms a trained one-shot selector; and it transfers to question forms absent from training. The comparison with Direct-SFT and the static control is replicated on a second student backbone, Qwen3-VL-4B.
\end{enumerate}

\section{Related Work}
\label{sec:related_work}

\paragraph{Medical VQA and 3D neuroimaging models.}
Medical visual question answering has traditionally been formulated as
single-shot prediction from an image and question, from radiology benchmarks
such as VQA-RAD \citep{lau2018vqarad} and SLAKE \citep{liu2021slake} to
instruction-tuned biomedical assistants such as LLaVA-Med
\citep{li2023llavamed}. Recent work extends multimodal modeling to volumetric
medical images. M3D-LaMed introduces image--text and instruction
data for 3D medical tasks \citep{bai2024m3d}, while RadFM targets generalist
reasoning across 2D and 3D radiological data \citep{wu2023radfm}.
Decipher-MR develops a vision--language foundation model for 3D MRI
\citep{yang2026deciphermr}, and NeuroQA evaluates multimodal models on
large-scale 3D brain MRI questions spanning anatomical, quantitative, and
clinical reasoning \citep{abbasi2026neuroqa}. EVA-Reason addresses a
complementary problem: whether a model can identify missing quantitative
evidence, acquire it over multiple steps, and use it to answer difficult
neuroimaging questions.

\paragraph{From visual representations to generated answers.}
Task-relevant information can remain accessible in internal representations
without being reflected in a model's output. Linear probing provides a way to test such accessibility \citep{alain2016probes}. Recent multimodal
analyses have examined how visual information evolves across the vision encoder,
projector, and language model \citep{verma2024crossmodal}, and shown that
information absent from generated responses may remain recoverable internally
\citep{zhao2024firsttoknow, fu2025hidden}. VLMs can also attend to correct visual evidence
while answering incorrectly \citep{liu2025seeing}, while projection layers may
alter representation geometry and reduce recoverability of fine-grained visual
information \citep{li2025lost}. Related architectural work emphasizes
the importance of the visual language interface \citep{mckinzie2024mm1}.
Our neuroimaging analysis compares an end-to-end image predictor,
linear probes of VLM representations, and direct generation using identical
subjects, targets, and evaluation folds. Rather than treating probing as an interpretability objective, we use it to motivate evidence
acquisition when predictive information remains accessible but is not reliably
translated into an answer.

\paragraph{Tool-augmented and programmatic visual reasoning.}
Language models can extend their capabilities by interleaving generation with
external actions. ReAct combines reasoning and actions \citep{yao2023react},
Toolformer learns to invoke external APIs \citep{schick2023toolformer}, and
Gorilla studies interaction with large API collections \citep{patil2023gorilla}.
In vision, VisProg generates modular programs for compositional reasoning
\citep{gupta2023visprog}, while ViperGPT composes vision and language modules
through code generation \citep{suris2023vipergpt}. V* uses LLM-guided visual
search to retrieve relevant image regions \citep{wu2024vstar}, and Visual
Program Distillation uses LLM-generated tool programs to train VLMs for
complex visual reasoning \citep{hu2024visualprogramdistillation}. EVA-Reason
similarly uses intermediate actions, but acquires named quantitative
neuroimaging measurements and learns to integrate them sequentially rather
than relying on a single-shot visual response.

\paragraph{Adaptive evidence and feature acquisition.}
Active feature acquisition (AFA) studies instance-specific, sequential
selection of which unobserved feature to acquire next from a partially
observed input. Prior work learns acquisition policies using cost-sensitive
sequential prediction, reinforcement learning, and non-greedy acquisition
strategies
\citep{contardo2016sequential,valancius2024acquisition,norcliffe2025stochastic}.
EVA-Reason instantiates active feature acquisition in neuroimaging reasoning:
the acquirable features are interpretable quantitative measurements exposed
through tools, acquisition depends on the question and previously observed
evidence, and the model chooses between requesting another measurement and
producing a final answer.

\paragraph{Learning from model-generated reasoning trajectories.}
Large models are increasingly used to supervise smaller models. Self-Instruct
uses model-generated instructions and responses for instruction tuning
\citep{wang2023selfinstruct}, while Distilling Step-by-Step uses
LLM-generated rationales to train smaller models \citep{hsieh2023distilling}.
In multimodal reasoning, Visual Program Distillation converts LLM-generated
programs into VLM supervision \citep{hu2024visualprogramdistillation}, and
strong language models can serve as judges for selecting model outputs
\citep{zheng2023llmjudge}. EVA-Reason follows this teacher-to-student paradigm
to learn an interactive evidence-acquisition policy: a frontier model
generates evidence-seeking trajectories, an LLM judge selects candidates, and
additional supervision targets next-action decisions at student-visited
states. Additional repair trajectories address difficult cases involving valid None answer options. The
combined supervision fine-tunes a compact 3B VLM to make tool-call and
final-answer decisions without the teacher or judge at inference time.

\section{Method}
\label{sec:method}

\subsection{EVA-Reason Overview}
\label{sec:method_overview}

EVA-Reason treats neuroimaging question answering as a sequential
evidence-acquisition problem. Given an MRI input $I$, question $q$, and
evidence history $H_t$, the model chooses between
\[
a_t \in
\{\texttt{TOOL\_CALL}(m_t),\ \texttt{FINAL}(y)\},
\]
where $m_t$ denotes a requested quantitative measurement. A successful tool
call returns evidence that is appended to $H_t$ before the next decision.
Thus, the model can acquire multiple measurements before producing a final
answer. During training, a trajectory-generating orchestrator (LLM~1) proposes
candidate trajectories, a judge (LLM~2) selects candidates, and
Qwen2.5-VL-3B-Instruct \citep{bai2025qwen25vl} serves as the student. The orchestrator and judge are used
only to construct supervision (see Section \ref{sec:supervision}). At inference time, the trained student interacts directly with the quantitative
evidence interface (Section~\ref{sec:evidence_interface}) and requires no frontier-model calls.

\begin{figure*}[t]
    \centering
    \includegraphics[width=\textwidth]{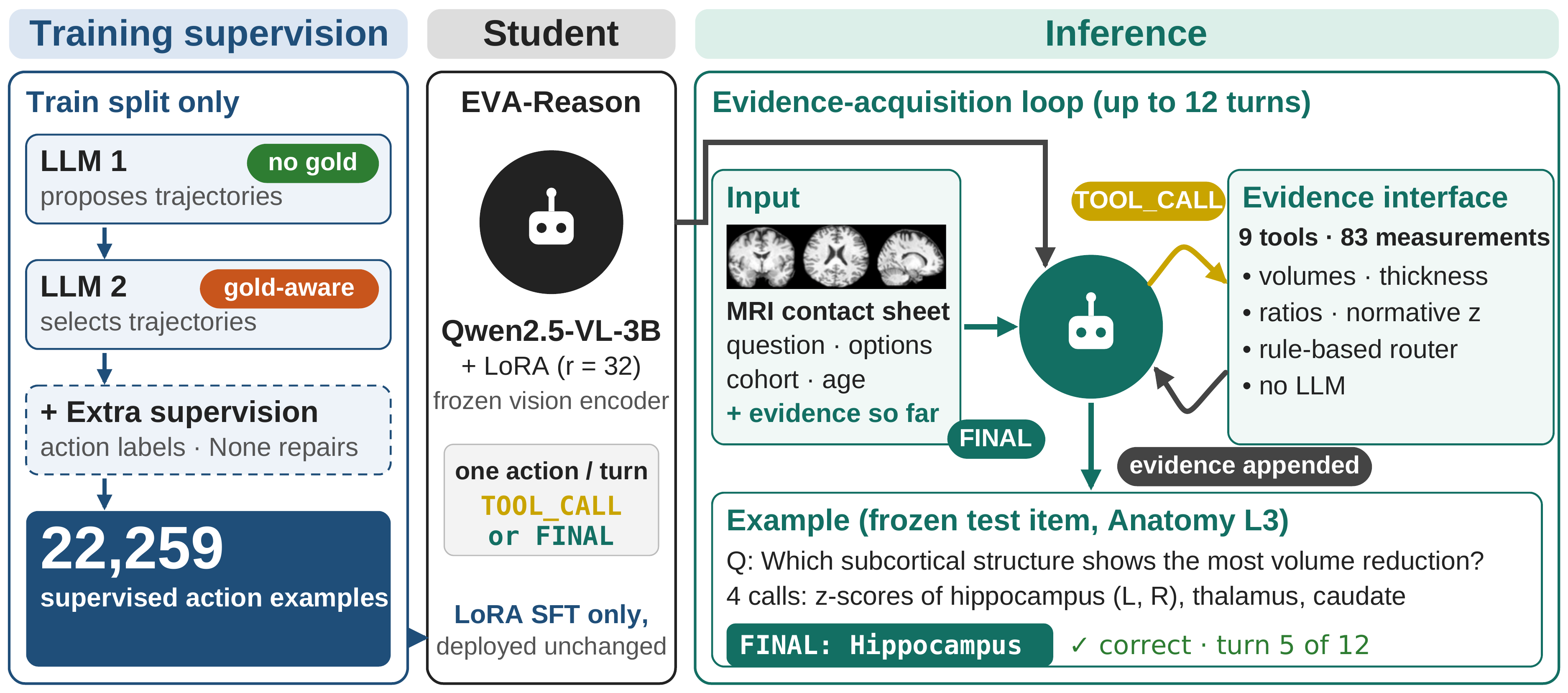}
\caption{\textbf{Overview of EVA-Reason.}
\textit{Left:} LLM~1 generates candidate trajectories without gold answers,
and LLM~2 selects them using a fixed training-only gold-aware rubric;
additional supervision yields 22,259 action examples.
\textit{Center:} Qwen2.5-VL-3B-Instruct is LoRA-tuned with a frozen vision
encoder to emit one \texttt{TOOL\_CALL} or \texttt{FINAL} per turn.
\textit{Right:} At inference, the student interacts with the shared nine-tool,
83-measurement interface for up to 12 turns, with returned evidence appended
after each call. EVA-Reason requires no frontier-model calls at inference.}
    \label{fig:eva_overview}
\end{figure*}

\subsection{Visual Input and Quantitative Evidence}
\label{sec:evidence_interface}

All evaluated models receive the same rendered T1-weighted MRI inputs. Each image is preprocessed and registered to MNI space using a structural MRI processing pipeline \citep{abbasi2025smri}, and rendered as one or two fixed 12-slice contact sheets according to the anatomical concepts in the question. Full preprocessing and rendering details are provided in Appendix~\ref{app:image_rendering}. The evidence interface exposes nine tools covering 83 quantitative
neuroimaging measurements, primarily FreeSurfer-derived regional volumes and
cortical thickness \citep{fischl2002wholebrain}. It additionally exposes
normalized measurements and cohort-specific normative quantities, including
PCNtoolkit brain-chart references where applicable
\citep{rutherford2022charting,rutherford2022pcntoolkit}. A rule-based semantic
router maps model requests to canonical measurements; the router itself uses
no LLM or learned retrieval model. The complete tool schema and routing rules
are provided in Appendix~\ref{app:tool_schema}.

For supervision and analysis, we use a frozen evidence audit that derives
required measurable concepts from the question text and answer options only,
without consulting the gold answer or hidden benchmark rule. Let $R$ denote
the required concepts and $c_r(s_t)\in\{0,0.5,1\}$ the evidence credit for concept $r$. We define
\[
C(s_t)=\frac{1}{|R|}\sum_{r\in R}c_r(s_t),
\]
and call a state sufficient when $C(s_t)=1$. A tool call is
evidence-improving when it strictly increases $C$. Detailed laterality and normative scoring rules are provided in
Appendix~\ref{app:sufficiency}.

\subsection{Evidence-Seeking Supervision}
\label{sec:supervision}

For each of the 9,437 training items, LLM~1 generates three
candidate multi-step trajectories, yielding 28,311 candidates. LLM~1 sees
only the student-visible state, including the MRI, question, answer options
when present, cohort, disclosed age, available tools, and evidence history,
and does not receive the gold answer or hidden benchmark rule. LLM~2 then
selects training trajectories using the gold answer and a fixed quality rubric. Eligible trajectories must produce a valid final
answer, satisfy fixed rubric thresholds, and pass the training-eligibility
criteria. After balancing high-frequency question strata, 6,031 selected
trajectories form the primary supervision source. LLM~2 is used only for training-data construction and never for test scoring. We augment these trajectories with three additional sources of supervision; an ablation trained on the judge-selected trajectories alone achieves comparable L3 accuracy, with no statistically significant difference from the full model (Appendix~\ref{app:direct_sft}), so these sources are an extension rather than a required component.
First, following the motivation of dataset aggregation
\citep{ross2011dagger}, LLM~1 provides next-action labels at states encountered
during earlier student rollouts. Second, we construct paired
acquisition-to-answer examples at difficult L3 states where additional
evidence is needed before a final answer. Third, we add targeted repair
trajectories for failures involving valid \emph{None} answers. Privileged
teacher-side information used to construct these labels is programmatically
verified to be absent from every student-visible prompt. After terminal-action weighting and prompt-level conflict resolution, the
final supervised corpus contains 22,259 examples:
18,978 from judge-selected trajectories,
1,768 from student-visited states,
1,072 from paired reach-sufficiency supervision, and
441 from None-repair trajectories.
Full construction counts, filtering rules, and corpus arithmetic are provided
in Appendix~\ref{app:corpus_construction}.

\subsection{Student Training and Inference}
\label{sec:student_training}

We fine-tune Qwen2.5-VL-3B-Instruct using LoRA with rank 32,
$\alpha=64$, and dropout 0.05 on the language-model attention projections.
The vision encoder, multimodal projector, and all other non-LoRA parameters
remain frozen. Training uses assistant-only supervised loss with a
4,096-token context window. The final model is trained for two epochs with
AdamW and contains 14.7M trainable parameters. Complete optimization details are reported in
Appendix~\ref{app:training_details}. At inference time, decoding is greedy. The model alternates between
\texttt{TOOL\_CALL} and \texttt{FINAL} for at most 12 turns, with early
termination after four consecutive unproductive turns. Episodes ending
without a valid \texttt{FINAL} are scored as incorrect. The same tool
interface, router, and execution loop are used for all Tool-ON comparison
models (see Section \ref{sec:model_evaluation}).
Representative L3 questions and EVA-Reason tool-call trajectories are shown
in Appendix~\ref{app:qualitative_examples}. All supervision uses the frozen training split, with zero subject overlap
across train, validation, and \texttt{test\_public}. Within each SFT run,
checkpoints are selected using an item-disjoint TRAIN monitor; the raw-corpus
SFT variant is selected on validation L3 accuracy, then frozen before a single
\texttt{test\_public} evaluation. Full details are provided in
Appendix~\ref{app:split_integrity}.

\section{Experimental Setup}
\label{sec:experiments}

\subsection{Benchmark and Evaluation Split}

We evaluate on a frozen set derived from the NeuroQA \texttt{test\_public} split, containing
1,283 questions from 590 subjects across five cohorts.
Primary accuracy analyses use the 939 closed-form questions, comprising
517 yes/no and 422 multiple-choice items; the remaining 344 open-ended
questions are run but excluded from normalized exact-match accuracy. Among the
closed-form questions, 373 are L1, 341 are L2, and 225 are L3. The L3 set
contains 57 Anatomy, 93 Reasoning, and 75 Presence questions. The 225 L3 items instantiate twelve recurring question forms, listed in
Appendix~\ref{app:test_composition} (Table~\ref{tab:l3_forms}). All model
comparisons use this frozen evaluation set. Training and model-selection details are provided in
Section~\ref{sec:student_training}.

\subsection{Models and Evaluation Conditions}
\label{sec:model_evaluation}
For supervision construction, LLM~1 is Claude Sonnet~4.6 and LLM~2 is Gemini~2.5 Pro. We compare EVA-Reason with Claude Sonnet 4.6, Claude Sonnet 5,
Claude Opus 5, Gemini 2.5 Pro, Gemini 2.5 Flash, GPT-4o,
GPT-5.5, Llama-4 Maverick, and MedGemma-4B-IT
\citep{sellergren2025medgemma}. EVA-Reason uses the frozen
Qwen2.5-VL-3B-Instruct student described in Section~\ref{sec:method}.
Exact model identifiers and completed evaluation conditions are reported in
Appendix~\ref{app:model_versions}. All nine comparison models are evaluated on the frozen
\texttt{test\_public} set under matched Tool-ON and Tool-OFF conditions.
In Tool-OFF, the model receives the frozen MRI panel or panels, question,
answer options when applicable, cohort, and disclosed age, and must answer
directly. In Tool-ON, the model additionally receives the common evidence
interface described in Section~\ref{sec:evidence_interface}. All Tool-ON
models use the same tool schemas, semantic router, backend, availability
rules, 12-turn limit, and termination protocol. Sex and site are not included
directly in the evaluation prompt; when available, they can only be requested
through the \texttt{subject\_context} tool. We additionally evaluate matched Qwen-3B controls with no quantitative
evidence and with a prespecified relevant-evidence set supplied upfront.
For the latter, a frozen deterministic mapping identifies relevant
measurements from the question and answer options only, without access to
the gold answer or hidden benchmark rule. The model then produces a single
final answer without tool calling or multi-turn interaction. An all-evidence
static condition is reported in Appendix~\ref{app:direct_sft}. No evaluation-time model receives the gold answer, hidden benchmark rule, question category, evidence audit, or sufficiency label. EVA-Reason makes no frontier-model calls at inference time.

\subsection{Scoring and Behavioral Metrics}

Our primary outcome is normalized exact-match accuracy. Predictions and answer
options are lower-cased, stripped of leading option-letter prefixes, and
normalized for punctuation and whitespace; a prediction is correct only when
the resulting text exactly matches the gold option. Overall accuracy is
computed over the 939 closed-form items and L3 accuracy over the 225
closed-form L3 items. As a formatting sensitivity analysis, we also report
option-prefix accuracy, which additionally accepts a response that begins with
the complete normalized text of the unique gold option, allowing trailing
explanatory text. The same rule is applied to every model. Full scoring rules
are given in Appendix~\ref{app:statistics_scoring}. We additionally characterize evidence-seeking behavior using answer rate,
reach-sufficiency, tool calls, redundant calls, and execution errors.
Reach-sufficiency is evaluated over the 200 sufficiency-scorable L3 items and
records whether the model reaches $C(s)=1$ before termination. It is a
behavioral diagnostic rather than an accuracy criterion: a model may answer
correctly without satisfying the audit, or acquire sufficient evidence and
still answer incorrectly. Because the audit measures complete coverage of predefined measurable concepts, $C(s)=1$ need not coincide with the minimal evidence sufficient to distinguish among answer options; a model may therefore answer correctly before reaching audit sufficiency.

\subsection{Statistical Analysis}

All accuracy comparisons are paired. To account for multiple questions per
subject, primary inference uses a subject-cluster bootstrap with 4,000
resamples (seed 0) and a two-sided paired sign-flip test over subject-level
accuracy differences with 20,000 Monte Carlo permutations. We additionally
report exact two-sided McNemar tests and paired item-level bootstrap intervals.
Subject-level inference remains primary. For the nine EVA-Reason versus
Tool-ON comparisons, secondary item-level $p$-values are Holm-corrected; all
remain significant. Tool-ON versus Tool-OFF comparisons use the same paired
analyses. Full definitions are given in Appendix~\ref{app:statistics}.
All model development precedes test evaluation, and the selected checkpoint
is frozen before its single \texttt{test\_public} evaluation.

\section{Results}
\label{sec:results}

\subsection{Predictive Information Is Linearly Decodable but Poorly Read Out}

On the controlled 279-subject task, an end-to-end CNN reaches 0.962 balanced
accuracy (95\% CI [0.927, 0.990]), while direct generation from both VLMs
remains at chance (0.333). We therefore probe their visual-token
representations to determine where task-relevant information remains linearly
accessible.

\begin{figure}[t]
    \centering
    \includegraphics[width=\linewidth]{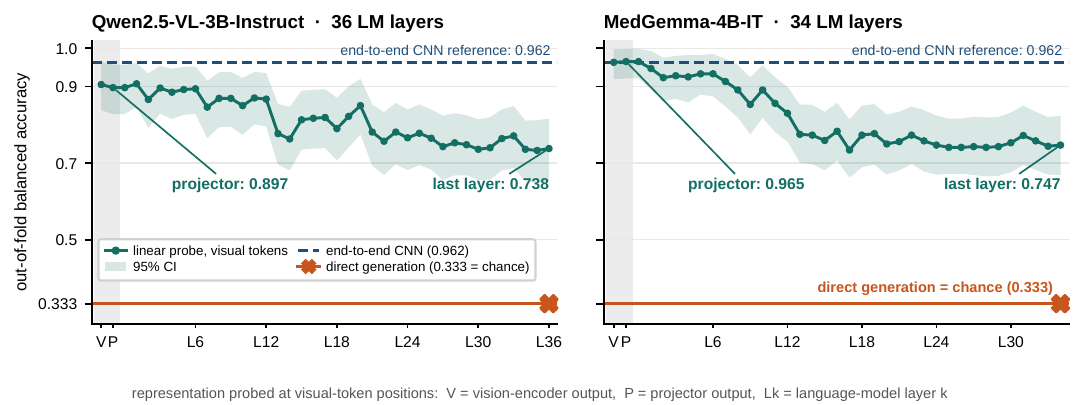}
    \caption{
    Layer-wise linear probes on the controlled 279-subject task (out-of-fold balanced accuracy, 95\% bootstrap CI; chance = 0.333). Projected visual tokens reach 0.897 (Qwen2.5-VL-3B) and 0.965 (MedGemma-4B-IT), declining to 0.738 and 0.747 at the final layer while remaining well above chance. The end-to-end CNN reaches 0.962; direct generation from both VLMs is at chance.
    }
    \label{fig:probe_layers}
\end{figure}

Figure~\ref{fig:probe_layers} shows that linear decodability declines across
later language-model layers. Language-side LoRA fine-tuning on the same folds, with the vision encoder and
projector frozen, raises Qwen2.5-VL generation from 0.333 to 0.743, below the
0.897 post-projector probe. Separately, five raw measurements raise zero-shot balanced accuracy from
0.623/0.496/0.342 to 0.894/0.776/0.686 for GPT-5.5/Gemini~2.5 Pro/
Claude Sonnet~5, respectively (Appendix~\ref{app:visual_probe}).

\subsection{Quantitative Evidence Helps Only When Models Can Use It}

\begin{figure*}[t]
    \centering
    \includegraphics[width=\textwidth]{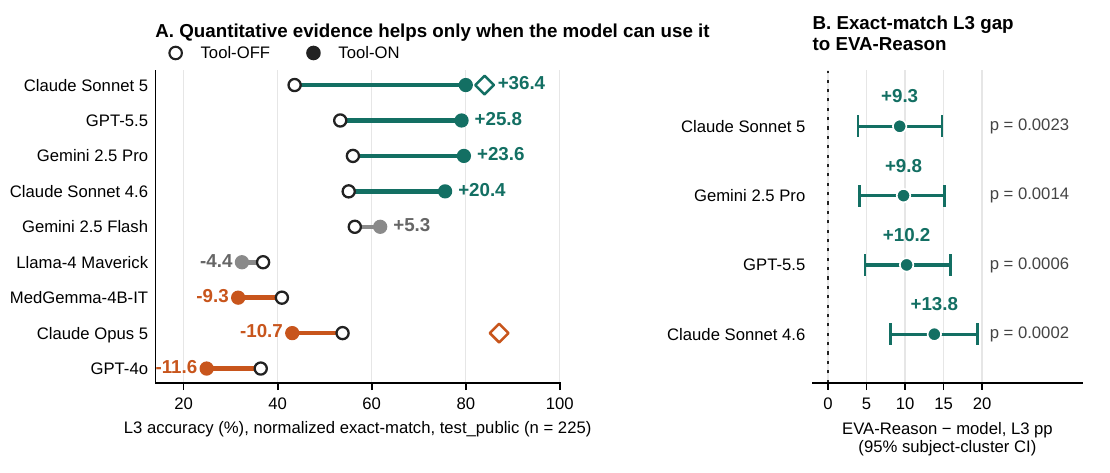}
\caption{\textbf{Quantitative evidence access and EVA-Reason on frozen
\texttt{test\_public}.}
\textit{(A)} L3 accuracy for nine models without tools (hollow) and with
the common evidence interface (filled); green, gray, and orange mark
significant gains, no significant change, and significant declines;
hollow diamonds mark option-prefix sensitivity (Sonnet~5: 84.0\%,
Opus~5: 87.1\%).
\textit{(B)} EVA-Reason minus the four strongest Tool-ON models on L3,
with 95\% subject-cluster CIs and sign-flip $p$-values.}
\label{fig:results}
\end{figure*}

Figure~\ref{fig:results}A compares Tool-OFF and Tool-ON performance across
nine models. Tool-OFF L3 accuracy ranges from 36.4\% (GPT-4o) to
56.4\% (Gemini 2.5 Flash), with strongly model-dependent effects of
quantitative evidence.

Four models improve significantly on L3: Claude Sonnet~5 from 43.6\% to
80.0\% ($+36.4$, 95\% CI [$+29.3,+43.6$], $p<0.0001$), GPT-5.5 from
53.3\% to 79.1\% ($+25.8$, [$+16.9,+34.2$], $p<0.0001$), Gemini~2.5 Pro
from 56.0\% to 79.6\% ($+23.6$, [$+16.4,+31.1$], $p<0.0001$), and Claude
Sonnet~4.6 from 55.1\% to 75.6\% ($+20.4$, [$+13.3,+28.0$], $p<0.0001$).

\subsection{EVA-Reason vs.\ Matched Controls and Frontier Models}

As summarized in Figure~\ref{fig:results}B, EVA-Reason reaches 96.4\%
accuracy over all 939 closed-form test items and 89.3\% on the 225 L3
questions, while answering every item. On L3, it exceeds Claude Sonnet~5 by
9.3 percentage points (95\% subject-cluster CI [$+3.9,+14.8$],
subject-level sign-flip $p=0.0023$), Gemini 2.5 Pro by 9.8 points
([$+4.1,+15.1$], $p=0.0014$), GPT-5.5 by 10.2 points
([$+4.8,+15.9$], $p=0.0006$), and Claude Sonnet~4.6 by 13.8 points
([$+8.1,+19.4$], $p=0.0002$). In the secondary item-level analysis, all four headline comparisons remain
significant after Holm step-down correction across all nine EVA-Reason versus
Tool-ON L3 comparisons (exact two-sided McNemar tests; maximum Holm-adjusted
$p=0.0052$). Under option-prefix sensitivity, EVA-Reason remains at 89.3\% L3, while
Sonnet~5 and Opus~5 reach 84.0\% and 87.1\%; the corresponding gaps are
not significant ($p=0.088$ and $0.52$;
Appendix~\ref{app:strict_lenient}). With three tool-use demonstrations, the
gaps also become nonsignificant for Sonnet~5 and GPT-5.5
(Appendix~\ref{app:fewshot}). Matched Qwen-3B controls further separate supervised adaptation and evidence selection. Static Relevant-Evidence provides a prespecified relevance reference: it reaches 88.9\% L3 accuracy versus 89.3\% for EVA-Reason (p=1.00), but requires a fixed deterministic question-to-measurement mapping. EVA-Reason instead selects evidence autonomously and reaches 96.4\% overall accuracy versus 94.6\% for the static control (+1.8 points, subject-level sign-flip p=0.036). The static mapping yields no measurement for 75/939 items. On L3, the models disagree on 33 items: EVA-Reason alone is correct on 17 and Static Relevant-Evidence alone on 16; 16 of the 17 EVA-only successes include evidence outside the prespecified static plan, and nine add a required concept under the frozen audit (Appendix~\ref{app:direct_sft}). A trained one-shot selector, built from the same judge-selected trajectories but requesting all evidence in a single batch without intermediate feedback, reaches 84.9\% L3 ($-4.4$ vs.\ EVA-Reason, 95\% CI [$-9.9,+0.9$]); a teacher-only sequential variant trained from the same teacher-trajectory source reaches 91.6\% ($+6.7$ vs.\ one-shot, [$+1.8,+11.6$]; Appendix~\ref{app:direct_sft}). On a second backbone, Qwen3-VL-4B, EVA-Reason reaches 89.8\% L3 versus 79.6\% for Direct-SFT and 92.4\% for Static Relevant-Evidence (n.s.), and on three question forms absent from training it reaches 71.3\% versus 39.6\% for Direct-SFT (Appendix~\ref{app:rebuttal}). EVA-Reason's L3 performance is not explained solely by template-associated answer priors. On the 57 L3 items whose gold answers oppose the TRAIN-template majority, EVA-Reason reaches 68.4\% accuracy versus 38.6\% for Direct-SFT (subject-level p=0.0058; Appendix D.5). EVA-Reason also runs locally on one L40S with lower observed latency and fewer output tokens than frontier comparators (Appendix~\ref{app:inference_efficiency}).

\begin{table}[t]
\centering
\small
\caption{
Normalized exact-match accuracy (\%) on frozen \texttt{test\_public}.
Overall: 939 closed-form items; L3: 225.
}
\label{tab:main_results}
\begin{tabular}{lccccc}
\toprule
Model & Overall & \textbf{L3} & Anat. & Reason. & Pres. \\
\midrule
\textbf{EVA-Reason (3B)} &
\textbf{96.4} & \textbf{89.3} &
\textbf{100.0} & 81.7 & 90.7 \\

Qwen-3B Direct-SFT &
64.5 & 82.2 &
86.0 & 73.1 & 90.7 \\

Qwen-3B Static Relevant-Evidence &
94.6 & 88.9 &
98.2 & 75.3 & \textbf{98.7} \\

Qwen-3B One-Shot Selector &
95.0 & 84.9 &
80.7 & 81.7 & 92.0 \\

Qwen-3B EVA-Reason, teacher-only &
96.5 & 91.6 &
91.2 & 88.2 & 96.0 \\

Claude Sonnet 5 &
93.6 & 80.0 &
68.4 & 86.0 & 81.3 \\

Gemini 2.5 Pro &
94.2 & 79.6 &
49.1 & \textbf{91.4} & 88.0 \\

GPT-5.5 &
94.1 & 79.1 &
70.2 & 88.2 & 74.7 \\

Claude Sonnet 4.6 &
93.0 & 75.6 &
49.1 & 83.9 & 85.3 \\
\bottomrule
\end{tabular}
\end{table}

\subsection{Evidence Acquisition and Failure Modes}

EVA-Reason returns a valid \texttt{FINAL} on every L3 episode; the
sufficiency audit is reached in 76/200 (38.0\%) scorable episodes, with
94.7\% accuracy (72/76) after sufficiency versus 86.3\% (107/124) otherwise. Consistent with its role as a behavioral coverage diagnostic rather than an
accuracy criterion, reach-sufficiency varies substantially across Tool-ON
models with similar L3 accuracy (Appendix Fig.~\ref{fig:reach_accuracy}). Failure analysis separates acquisition/stopping from integration errors
(Appendix~\ref{app:failure_analysis}). Evidence-feedback interventions probe evidence use and sequential adaptation.
Replacing returned values with same-cohort donor values while fixing the
tool-call sequence reduces L3 accuracy from 89.3\% to 69.8\%. Withholding
values during acquisition and revealing them only afterward reduces L3 to
76.9\% ($-12.4$ points, 95\% subject-cluster CI [$-16.9,-7.6$],
$p=5\times10^{-5}$), despite exposing 4.80 versus 3.5 scalar values per item.
Acquisition sets have mean Jaccard similarity 0.709, consistent with
intermediate evidence influencing subsequent selection and stopping
(Appendix~\ref{app:evidence_intervention}). Removing the rendered MRI panels while retaining subject-specific MRI-derived
quantitative evidence produces little L3 change for EVA-Reason and the
strongest Tool-ON models, whereas several Tool-OFF models remain sensitive
to image removal (Appendix~\ref{app:noimage}). Thus, under Tool-ON conditions, performance is driven primarily by
MRI-derived quantitative evidence rather than direct dependence on the
rendered panels, isolating evidence acquisition and integration as the
primary capability evaluated here; the setting is nevertheless not
imaging-free because the retained evidence is itself MRI-derived. Excluding ABCD from training yields
97.8\% overall and 90.3\% L3 on 271 held-out items (62 L3), versus 98.5\%
and 93.5\% for standard EVA-Reason
(Appendix~\ref{app:cohort_holdout}).

\section{Discussion and Limitations}
\label{sec:discussion}

Our results separate three capabilities that are often conflated in multimodal
systems: retaining linearly decodable visual information, translating that
information into a generated answer, and acquiring additional quantitative
evidence.
The representation probe shows that predictive information can remain
linearly accessible even when direct generation is at chance. In contrast to natural-image evaluations~\citep{fu2025hidden}, linear decodability degrades across language-model layers rather than remaining constant (Figure~\ref{fig:probe_layers}). The gap between answer-only supervision and evidence-equipped models reflects access to quantitative evidence; what EVA-Reason adds is reaching the accuracy of a static control without any hand-built question-to-evidence mapping, a 6.7-point L3 gain for its sequential teacher-only variant over a one-shot selector trained from the same teacher trajectories, and transfer to question forms absent from training, all with a compact 3B model and no frontier-model calls at inference.

Counter-majority analysis further shows that EVA-Reason's L3 performance is not explained solely by template-associated answer priors (Appendix~\ref{app:direct_sft}). 
Performance is largely preserved when ABCD is excluded from training
(Appendix~\ref{app:cohort_holdout}). The evidence interface uses
FreeSurfer-derived measurements and cohort-specific normative resources, 
and the sufficiency audit applies to 200 of 225 L3 items and is designed
to assess measurement coverage rather than enumerate all valid reasoning
paths. Notably, the PCNtoolkit normative z-scores exposed through the interface are
not used to construct NeuroQA labels, and benchmark decision thresholds are
not exposed to evaluated models (Appendix~\ref{app:test_composition}). The headline L3 comparisons also remain significant after excluding all 41
``NOT present'' Presence items (Appendix~\ref{app:l3_family_results}). Three-shot tool-use demonstrations raise
Sonnet~5/GPT-5.5/Gemini~2.5 Pro to 86.7/86.2/82.2\% L3, showing that few
demonstrations can substantially improve evidence acquisition
(Appendix~\ref{app:fewshot}). The present evaluation focuses on structural T1 MRI and a quantitative
neuroimaging evidence interface; extension to other imaging modalities and
measurement pipelines remains future work.

Finally, Direct-SFT, Static Relevant-Evidence, and EVA-Reason reach 64.5/82.2\%, 94.6/88.9\%, and 96.4/89.3\% overall/L3. Full-Evidence reaches 94.7\% L3 when the full evidence set (138.6 values/item) is supplied upfront; EVA-Reason reaches 89.3\% while selecting 3.5 values/item, at the cost of 4.3 generation calls per item (Appendix~\ref{app:inference_efficiency}). Selective acquisition and exhaustive exposure are therefore different operating points, not competing accuracy claims. A trained one-shot selector (84.9\% L3) is the appropriate nonsequential comparison; the open-loop intervention (76.9\%) is retained as a secondary test of feedback dependence (Appendix~\ref{app:evidence_intervention}).

\subsection*{Acknowledgments}

This research was supported in part by the National Institutes of Health
grant numbers AG089169, AG047366 and AG084471. The content is solely the
responsibility of the authors and does not necessarily represent the official
views of the NIH. This study was also supported by the Stanford University
Institute for Human-Centered AI (HAI) Hoffman-Yee Award and by Google Cloud
credits awarded through the Google TPU Builders program.

Data used in this work were obtained from the Human Connectome Project
(HCP Young Adult, HCP-Aging, and HCP-Development), the Adolescent Brain
Cognitive Development (ABCD) Study, and the Alzheimer's Disease Neuroimaging
Initiative (ADNI).

\clearpage

\subsection*{AI Use Statement}

Generative AI tools were used for language and grammar editing of the
manuscript and for assistance with code generation and debugging. All scientific content,
research questions, methodological decisions, experimental design, analyses,
interpretation of results, and conclusions were developed and verified by the
authors. The authors reviewed all AI-assisted output and take full
responsibility for the content of this paper.

\subsection*{Ethics Statement}

This work uses existing de-identified neuroimaging data and collects no new
data from human participants. The datasets underlying the NeuroQA benchmark
are used under their applicable access conditions, licenses, and data-use
agreements. The study does not attempt to re-identify participants, and no
personally identifying information is provided to the evaluated models.

EVA-Reason is developed and evaluated as a research system for studying
multimodal neuroimaging reasoning and adaptive evidence acquisition. It is
not intended for clinical diagnosis, treatment selection, or other
patient-level medical decision making. The quantitative evidence interface
relies primarily on FreeSurfer-derived anatomical measurements, normalized
quantities, and cohort-specific normative references. These resources may
reflect biases associated with source cohorts, demographic composition,
imaging protocols, preprocessing methods, and normative reference
populations. Performance reported in this work should therefore not be
interpreted as evidence of clinical validity or guaranteed generalization to
populations, institutions, diseases, or imaging protocols not represented in
the evaluation.

Frontier models are used during supervision construction, as described in
Section~\ref{sec:method}. Claude Sonnet~4.6 generates candidate
evidence-seeking trajectories and Gemini~2.5 Pro selects training
trajectories. These models are not used by EVA-Reason at inference time.

\subsection*{Reproducibility Statement}

Section~\ref{sec:method} describes the EVA-Reason formulation, quantitative
evidence interface, supervision construction, student training, inference
procedure, and split-integrity protocol. Section~\ref{sec:experiments}
specifies the frozen evaluation set, comparison models, Tool-ON and Tool-OFF
conditions, scoring rules, behavioral metrics, and statistical analysis.

The appendix provides additional implementation details. MRI preprocessing
and rendering are described in Appendix~\ref{app:image_rendering}; the
quantitative evidence interface and semantic routing procedure in
Appendix~\ref{app:tool_schema}; and the evidence-sufficiency audit in
Appendix~\ref{app:sufficiency}. Supervision construction, filtering, and
corpus accounting are reported in
Appendix~\ref{app:corpus_construction}. Optimization settings are provided in
Appendix~\ref{app:training_details}. Checkpoint selection,
variant selection, and split integrity are documented in
Appendix~\ref{app:split_integrity}. Exact evaluated model versions and
inference configurations are given in Appendix~\ref{app:model_versions},
while scoring procedures and statistical tests are specified in
Appendix~\ref{app:statistics_scoring} and
Appendix~\ref{app:statistics}. The controlled representation-probing
experiment is reported in Appendix~\ref{app:visual_probe}.
The implementation is available at \url{https://github.com/mhabbasiit/eva-reason}.

\bibliography{iclr2027_conference}
\bibliographystyle{iclr2027_conference}

\appendix

\section{Visual Representation Probe}
\label{app:visual_probe}

We test whether predictive neuroimaging information remains linearly
decodable from a VLM's visual representations even when the model does not
express that information in its generated answer.

The controlled task uses 279 HCP-YA subjects (one session each), labelled
with a three-class bilateral-concordant lateral-ventricle normative band
(LOW 22, NORMAL 217, HIGH 40). The 12 fixed-geometry R1-V ventricular tiles
of each subject are the image input. An end-to-end CNN trained on these
12 tiles as input channels serves as the reference and is evaluated by
out-of-fold balanced accuracy over five subject-level folds
(57/57/55/55/55). Every probe below uses the same subjects, labels, folds,
and metric; chance balanced accuracy is 0.333. No metadata variables
(age, sex, or intracranial volume) are supplied to any representation probe.

The primary probe presents the 12 R1-V tiles as 12 separate 256$\times$256
RGB images, producing 972 visual tokens for Qwen2.5-VL-3B and 3,072 for
MedGemma-4B-IT. We use Qwen2.5-VL-3B-Instruct at frozen revision
\texttt{66285546} and MedGemma-4B-IT at revision \texttt{290cda5e}.

Frozen features are mean-pooled over the visual-token positions and extracted
from:
\begin{enumerate}
    \item the vision-encoder output before the projector;
    \item the projector output, i.e.\ visual tokens entering the language model;
    \item a middle language-model layer (layer 18 of 36 for Qwen2.5-VL-3B;
    layer 17 of 34 for MedGemma-4B-IT); and
    \item the final language-model layer (36 / 34, after final normalization).
\end{enumerate}
For the layer-wise analysis in Figure~\ref{fig:probe_layers}, the same
procedure is applied to every language-model layer of the 12-tile input.
Layer 0 denotes the embedding output, which is identical to the projector
output, and layer $k$ denotes the output of decoder block $k$.

Each probe uses a \texttt{StandardScaler} followed by multinomial logistic
regression with L2 regularization. The regularization parameter is selected
from
\[
C\in\{0.001,0.01,0.1,1\}
\]
by inner stratified five-fold cross-validation using balanced accuracy
(shuffle seed 1234), performed only within the training fold of each outer
fold. Class weights are balanced, the solver is L-BFGS, and no PCA or other
dimensionality reduction is used. All 95\% confidence intervals below,
including the CNN reference, are percentile intervals from 2,000
subject-level bootstrap resamples of the out-of-fold predictions (seed 0).

\begin{table*}[t]
\centering
\caption{Balanced accuracy of the controlled CNN reference, frozen
representation probes, fine-tuned generation, and direct generation on the
same 279-subject task.}
\label{tab:visual_probe}
\begin{tabular}{lcc}
\toprule
Representation / readout &
Qwen2.5-VL-3B &
MedGemma-4B-IT \\
\midrule
\multicolumn{3}{l}{\emph{Reference and CNN-study controls}} \\
End-to-end CNN reference & \multicolumn{2}{c}{0.962 [0.927, 0.990]} \\
ICV-only control & \multicolumn{2}{c}{0.459} \\
Whole-brain-R0 control & \multicolumn{2}{c}{0.411} \\
\midrule
\multicolumn{3}{l}{\emph{Frozen VLM representation probes}} \\
Vision encoder & 0.905 [0.838, 0.964] & 0.964 [0.919, 0.997] \\
Post-projector / LLM input & 0.897 [0.828, 0.957] & 0.965 [0.921, 0.998] \\
Middle LLM layer (18 / 17) & 0.790 [0.707, 0.870] & 0.735 [0.662, 0.814] \\
Final LLM layer (36 / 34) & 0.738 [0.653, 0.816] & 0.747 [0.669, 0.824] \\
\midrule
Fine-tuned generation (Qwen, LM-side LoRA) & 0.743 [0.668, 0.822] & -- \\
Direct generation & 0.333 & 0.333 \\
\bottomrule
\end{tabular}
\end{table*}

For direct zero-shot generation, each model receives the same 12 images with
a system prompt identifying them as MRI slices through the lateral ventricles
of an HCP Young Adult subject and asking the model to judge ventricular volume
relative to age- and sex-matched norms. The user prompt provides cohort, age
in whole years, and sex and asks whether bilateral lateral-ventricular volume
is \emph{LOW}, \emph{NORMAL}, or \emph{HIGH}, with an instruction to answer
with exactly one of these labels. Decoding is greedy with at most 16 new
tokens, and every response parses to one of the three labels. Qwen2.5-VL
predicts \emph{HIGH} for all 279 subjects, while MedGemma predicts
\emph{NORMAL} for 278 of 279, yielding balanced accuracy 0.333 for both.
This protocol is separate from the benchmark evaluation. 

\paragraph{Fine-tuned generation.}
To test whether supervised adaptation improves generated readout, we
fine-tune Qwen2.5-VL with language-side LoRA using the same five subject-level
folds, while keeping the vision encoder and multimodal projector frozen. Each fold uses a fresh language-side LoRA ($r=32$, $\alpha=64$, dropout
$=0.05$; \texttt{q/k/v/o} projections), three epochs (96 optimizer steps),
micro-batch 1 with gradient accumulation 16, AdamW at $10^{-4}$,
class-balanced oversampling, seed 20260914, and the fixed end-of-training
checkpoint; decoding is greedy with 16 new tokens.
Pooled out-of-fold balanced accuracy reaches 0.743
(95\% CI [0.668, 0.822]), compared with 0.333 for frozen direct generation
and 0.897 for the frozen post-projector linear probe. The difference from the frozen final-layer probe is small and not significant
($\Delta=+0.005$, 95\% paired-bootstrap CI [$-0.101,+0.108$],
sign-flip $p=0.127$). In contrast, fine-tuned generation remains significantly
below the post-projector probe ($\Delta=-0.154$,
[$-0.254,-0.050$], $p=0.0114$).
All 279 responses are parseable; per-class recall is 0.409 for LOW, 0.945
for NORMAL, and 0.875 for HIGH, with residual error concentrated in the
minority LOW class ($n=22$). We run this adaptation control only for
Qwen2.5-VL, the EVA-Reason student backbone; MedGemma is retained as a
frozen-representation comparison.

\paragraph{Explicit quantitative evidence.}
We additionally evaluate GPT-5.5, Gemini~2.5 Pro, and Claude Sonnet~5 on the
same 279-subject task with five raw volumetric measurements provided upfront:
left and right lateral-ventricle volume, total ventricular volume, intracranial
volume, and whole-brain volume. No normative z-score, target band, or gold
label is provided, and no training, tool calling, or sequential interaction is
used.

\begin{table}[t]
\centering
\small
\caption{Zero-shot balanced accuracy on the controlled task with MRI alone or
with five raw volumetric measurements provided upfront.}
\label{tab:probe_explicit_evidence}
\begin{tabular}{lccc}
\toprule
Model & MRI-only & + Raw measurements & $\Delta$ \\
\midrule
GPT-5.5         & 0.623 & 0.894 & +0.271 \\
Gemini 2.5 Pro  & 0.496 & 0.776 & +0.280 \\
Claude Sonnet 5 & 0.342 & 0.686 & +0.344 \\
\bottomrule
\end{tabular}
\end{table}

Raw measurements improve balanced accuracy for all three frontier models.
This controlled analysis tests whether explicit quantitative information can
improve readout; it does not test adaptive versus static evidence acquisition.

We additionally repeat the probe using a single 768$\times$256 contact-sheet
input. The qualitative pattern remains: post-projector balanced accuracy is
0.860 for Qwen and 0.868 for MedGemma; middle/final language-model probes are
0.692/0.670 and 0.764/0.707, respectively. Direct generation remains at
0.333 for Qwen and 0.330 for MedGemma.

These findings show that predictive information remains linearly decodable
after visual projection, is not reflected in zero-shot generated answers,
and is partially recovered by supervised language-side adaptation. Two
caveats apply. First, the linear probe and fine-tuned generator are different
supervised readouts, so the numerical proximity between fine-tuned generation
and the frozen final-layer probe should be interpreted descriptively rather
than as evidence of equivalence. Second, the decrease in later-layer probe
performance indicates reduced linear accessibility inside the frozen language
model, not that the information is destroyed.

\section{Additional Method and Reproducibility Details}
\label{app:reproducibility}

This appendix provides implementation details omitted from the main paper for
space. Unless otherwise stated, all values below are taken from the frozen
data-construction, training, and evaluation artifacts used for the final
EVA-Reason model.

\subsection{MRI Rendering and Visual Inputs}
\label{app:image_rendering}

All models are evaluated using the same rendered T1-weighted MRI inputs.
Source volumes are registered to MNI nonlinear space, z-score normalized,
and spatially cropped before rendering.

The frozen renderer extracts 12 slices at predefined world-coordinate
locations. Slices are intensity-windowed using the 1st--99th percentile and
combined into a $6\times2$ contact sheet with a final resolution of
$768\times256$ pixels.

Two predefined panel configurations, R1HB and R1VH, provide complementary
anatomical views. Depending on the anatomical concepts referenced by a
question, each benchmark item receives one or two contact sheets. For a given
item, all evaluated models receive exactly the same rendered PNG input.

\subsection{Quantitative Evidence Interface}
\label{app:tool_schema}

The evidence interface contains nine canonical tools spanning 83
FreeSurfer-derived quantitative measurement keys
\citep{fischl2002wholebrain}. These comprise 59 volumetric measurements
in mm$^3$ and 24 cortical-thickness measurements in mm, with 41 core
measurements available across all FreeSurfer cohorts.

\begin{table*}[t]
\centering
\caption{Quantitative evidence tools available to EVA-Reason and Tool-ON
comparison models.}
\label{tab:full_tool_schema}
\small
\begin{tabular}{lll}
\toprule
\textbf{Tool} & \textbf{Evidence provided} & \textbf{Units} \\
\midrule
\texttt{subcortical\_volume} & Bilateral subcortical structure volume & mm$^3$ \\
\texttt{cortical\_thickness} & Regional cortical thickness & mm \\
\texttt{cortical\_volume} & Regional cortical gray-matter volume & mm$^3$ \\
\texttt{global\_measure} & Global brain-volume measurements & mm$^3$ \\
\texttt{laterality} & Bilateral values and asymmetry & mm$^3$/mm, index \\
\texttt{normalized\_volume} & Volume normalized by a global measure & ratio / \% \\
\texttt{normative\_zscore} & Normative deviation for a measurement & z-score \\
\texttt{subject\_context} & Age, sex, or site & -- \\
\texttt{mri\_panel} & Requested anatomical MRI panel & -- \\
\bottomrule
\end{tabular}
\end{table*}

Normative z-scores are obtained from frozen PCNtoolkit lifespan models
conditioned on age, sex, and site
\citep{rutherford2022charting,rutherford2022pcntoolkit}.
Only cohort--measurement pairs passing the frozen calibration criteria are
available through the normative tool.

\paragraph{Semantic router.}
Tool requests are resolved by a deterministic rule-based router using fixed
concept mappings and cohort-specific tool availability. No LLM, embedding
retrieval, or learned routing model is used. Invalid or unavailable tool
requests are returned as explicit error observations. The same evidence
interface and router are used for EVA-Reason and all Tool-ON comparison
models.

\subsection{Evidence Sufficiency}
\label{app:sufficiency}

The evidence audit determines whether the observations collected at a state
cover the measurable requirements expressed by the question. Requirements are
derived deterministically from the frozen question text and answer options,
without access to the gold answer, benchmark rule, or hidden decision
threshold.

For item $i$, the requirement set $R_i$ is constructed from measurable
concepts identified by a fixed concept dictionary and restricted to
measurements available through the item's cohort-specific tools. Morphological
concepts outside the quantitative evidence interface are excluded. Items
without a non-empty explicit requirement set are not scored for sufficiency.

Each required concept maps to canonical measurement keys and a laterality
mode: \emph{bilateral}, \emph{one-side}, \emph{aggregate}, or
\emph{aggregate-or-bilateral}. Let $l_r$, $r_r$, and $a_r$ indicate whether
left, right, and aggregate evidence has been observed for requirement $r$.
Concept credit is

\[
c_r(s)=
\begin{cases}
(l_r+r_r)/2, & \text{bilateral},\\
\max(l_r,r_r), & \text{one-side},\\
a_r, & \text{aggregate},\\
\max(a_r,(l_r+r_r)/2), & \text{aggregate-or-bilateral}.
\end{cases}
\]

Thus $c_r(s)\in\{0,0.5,1\}$. For normative requirements,
\texttt{normative\_zscore} provides credit when a calibrated normative
reference is available; otherwise, the corresponding descriptive measurement
can provide credit.

Overall evidence credit is

\[
C(s)=\frac{1}{|R_i|}\sum_{r\in R_i}c_r(s),
\]

and a state is considered sufficient iff $C(s)=1$. The sufficiency turn is
the first successful tool-call index after which this condition holds. A call
is \emph{credit-raising} if it strictly increases $C(s)$. Only evidence
returned by successful tool calls is counted.

The same frozen evidence-audit implementation is used for paired supervision,
reach-sufficiency evaluation, and all reported sufficiency diagnostics. The
audit itself is never exposed to the model at inference time.

\subsection{Trajectory-Generating Orchestrator}
\label{app:orchestrator_prompt}

Claude Sonnet 4.6 is used as the trajectory-generating orchestrator. For each
of the 9,437 TRAIN items, three independent candidate trajectories are
generated:
\[
9{,}437\times3=28{,}311.
\]

\begin{table}[t]
\centering
\caption{Orchestrator generation configuration.}
\label{tab:orchestrator_config}
\begin{tabular}{ll}
\toprule
Model & \texttt{claude-sonnet-4-6} \\
Candidates per item & 3 \\
Temperature & 1.0 \\
Thinking budget & 2,048 tokens \\
Maximum output tokens & 4,096 \\
Maximum interaction turns & 12 \\
Early stop & 4 consecutive unproductive turns \\
\bottomrule
\end{tabular}
\end{table}

The orchestrator sees only student-visible information: the question, answer
options when present, cohort, disclosed age, available tool schemas, MRI
panels, evidence accumulated so far, and the turn counter. It does not receive
the gold answer, benchmark category, rule family, hidden rule, or hidden
threshold.

The exact frozen system instruction is:

\begin{quote}
\small
You are an expert neuroimaging analyst answering one question about one
subject's brain MRI.

You work step by step. On each turn you either call ONE tool to acquire
evidence, or give your final answer.

Respond with a single valid JSON object and nothing else.

To acquire evidence:

\texttt{\{"thought": "<why this evidence, in scientific terms>",}\\
\texttt{"action": "TOOL\_CALL", "tool": "<tool name>",}\\
\texttt{"args": \{<arguments>\}\}}

To answer:

\texttt{\{"thought": "<how the evidence you gathered supports this conclusion>",}\\
\texttt{"action": "FINAL", "answer": "<your answer>"\}}

Guidance:
\begin{itemize}
    \item Acquire the evidence you actually need to answer THIS question, and
    stop when you have it.
    \item A tool returns a measured quantity, never a judgement.
    Interpretation is yours.
    \item If a tool reports that something is unavailable, adapt rather than
    repeat the same call.
    \item Do not write any text outside the JSON object.
\end{itemize}
\end{quote}

The user turn contains the question; answer options, or an explicit
open-ended marker; subject context including cohort and disclosed age;
available tool schemas; evidence acquired so far; the current turn count out
of 12; and an instruction to make one tool call or return the final answer.
\subsection{Gemini Judge and Candidate Selection}
\label{app:judge_rubric}

Candidate trajectories are evaluated by \texttt{gemini-2.5-pro} with
temperature 0. Unlike the orchestrator, the judge receives the gold answer
and benchmark category because its role is training-data construction rather
than deployed inference.

Candidates must satisfy the following hard requirements:
\begin{itemize}
    \item the episode produced a final answer;
    \item the judge output is parseable;
    \item no backend failure occurred; and
    \item closed-form items are answered correctly.
\end{itemize}

Eligible candidates are evaluated on seven axes, each scored from 1 to 5,
where 5 is best.

\begin{table}[t]
\centering
\caption{Frozen Gemini judge rubric.}
\label{tab:judge_weights}
\begin{tabular}{lcp{0.52\columnwidth}}
\toprule
Axis & Weight & Definition \\
\midrule
\texttt{relevance} & 0.15 &
Selected tools are those an expert would consider informative. \\
\texttt{evidence\_coverage} & 0.20 &
Evidence required by the question was acquired. \\
\texttt{sufficiency} & 0.25 &
Acquired evidence supports the conclusion drawn. \\
\texttt{efficiency} & 0.05 &
Evidence was acquired directly without unnecessary wandering. \\
\texttt{answer\_consistency} & 0.20 &
Reasoning entails the final answer and the answer is correct. \\
\texttt{premature\_stopping} & 0.10 &
The trajectory continued acquiring evidence until it could answer. \\
\texttt{tool\_economy} & 0.05 &
No redundant, repeated, or uninformative tool calls. \\
\bottomrule
\end{tabular}
\end{table}

The judge additionally produces \texttt{answer\_correct}
(true/false, or null for open-ended items) and an
\texttt{sft\_eligible} flag. The normalized weighted score is
\[
J(\tau)
=
\frac{\sum_i w_i s_i - 1}{4},
\]
mapping the weighted 1--5 rubric scale to $[0,1]$.

A candidate is eligible for supervised training only if
\[
\texttt{sft\_eligible}=\texttt{true},
\qquad
J(\tau)\geq0.70,
\qquad
s_i>2\ \forall i.
\]

Overall, 9,086 of the 28,311 candidate trajectories are selected
(32.1\%). To reduce over-representation of high-frequency strata,
L1-Measurement is capped from 2,500 to 700 trajectories and L2-Location
from 2,055 to 800, yielding 6,031 trajectories for the main teacher
component.
\subsection{Student-Visited-State Supervision}
\label{app:student_state_details}

To expose the student to states induced by its own behavior, we collect
teacher next-action labels at states visited by earlier student policies,
following the motivation of dataset aggregation
\citep{ross2011dagger}.

Two collection rounds are used:
\begin{itemize}
    \item \textbf{Iteration 1:} greedy rollouts of a partially supervised
    student on 800 difficult TRAIN items produce 1,002 states and 992 teacher
    labels.
    \item \textbf{Iteration 2:} rollouts of the updated student on 1,000
    TRAIN items under fixed sampling quotas produce 1,248 additional
    candidate states.
\end{itemize}

Across both rounds, Claude produces 2,240 next-action labels, including
1,020 \emph{KEEP} labels for states where the teacher agrees with the
student's proposed action. The resulting supervision therefore contains both
corrections and successful student actions.

For labeling, the teacher receives the same student-visible context together
with a supervisor-only gold-information block. Programmatic checks verify
that privileged information is absent from the student-visible prompt.

After corpus-level prompt-conflict deduplication, student-visited-state
supervision contributes 1,768 training examples.
\subsection{Paired Reach-Sufficiency Supervision}
\label{app:pair_details}

Paired acquisition-to-answer supervision is constructed from earlier student
rollouts at evidence-insufficient L3 states. Source states include premature
final answers, unavailable requests, unproductive stalls, and error-recovery
states.

The source contains 485 ACQUIRE$\rightarrow$FINAL pairs comprising 1,317
supervised states. For labeling, Claude receives the student-visible context
together with a supervisor-only block containing the gold answer,
cohort-specific tool availability, and the current evidence audit.
Programmatic checks verify that this privileged information is absent from the
student-visible prompt.

Targets are objectively gated. A \texttt{TOOL\_CALL} is accepted only if it
is executable and strictly increases evidence credit. A \texttt{FINAL} is
accepted only when the state is sufficient and the answer matches the gold
answer; otherwise, the target is replaced according to the frozen
pair-construction rule.

After prompt-conflict deduplication, this source contributes 1,072 training
examples across 400 TRAIN items.
\subsection{None-Repair Supervision}
\label{app:none_repair}

A targeted repair set addresses a recurring failure mode involving valid
\emph{None} answer options. We identify 128 TRAIN items displaying this
failure pattern and generate 624 candidate repair trajectories using a
generic repair instruction that does not expose the gold answer or hidden
threshold.

A candidate is accepted only when:
\begin{enumerate}
    \item its final answer is correct;
    \item all required candidates have been measured;
    \item no redundant request occurs;
    \item no unavailable request occurs;
    \item the stopping criterion is satisfied; and
    \item at most one repair trajectory is retained per candidate item.
\end{enumerate}

This process yields 61 accepted trajectories. Before terminal weighting they
contain 380 supervised turns. Duplicating each of the 61 final-answer turns
produces 441 rows for corpus assembly.

\subsection{Full Corpus Construction Ledger}
\label{app:corpus_construction}

Table~\ref{tab:corpus_ledger} summarizes the construction of the final
supervised fine-tuning corpus.

\begin{table*}[t]
\centering
\caption{Construction ledger for the final raw SFT corpus.}
\label{tab:corpus_ledger}
\begin{tabular}{lrrrrr}
\toprule
Stage &
Teacher &
Student-state &
Paired &
None-repair &
Total \\
\midrule
Initial rows &
19,252 & 2,240 & 1,317 & 380 & 23,189 \\
FINAL duplication &
+1,935 & 0 & 0 & +61 & +1,996 \\
Invalid-action exclusion &
$-1$ & 0 & 0 & 0 & $-1$ \\
Pre-deduplication &
21,186 & 2,240 & 1,317 & 441 & 25,184 \\
Prompt-conflict dedupe &
$-2,208$ & $-472$ & $-245$ & 0 & $-2,925$ \\
\midrule
Final \texttt{raw.jsonl} &
18,978 & 1,768 & 1,072 & 441 & 22,259 \\
\bottomrule
\end{tabular}
\end{table*}

Prompt-conflict deduplication retains a single training target for prompts
associated with conflicting actions while preserving intentional
terminal-action weighting.

The final corpus contains 22,259 examples: 18,978 from selected teacher
trajectories, 1,768 from student-visited states, 1,072 from paired
acquisition-to-answer supervision, and 441 targeted \emph{None}-repair
examples.

Examples are partitioned by deterministic item hash into 21,249 fitting rows
and 1,010 monitor rows. Monitor evaluation collapses identical prompts,
yielding 929 unique monitor prompts; this deduplication does not alter the
fitting partition.
\subsection{SFT Configuration}
\label{app:training_details}
Table~\ref{tab:full_training_config} summarizes the optimization,
adaptation, and hardware configuration of the final EVA-Reason SFT run.

\begin{table}[t]
\centering
\caption{Complete SFT configuration for the final EVA-Reason run.}
\label{tab:full_training_config}
\begin{tabular}{ll}
\toprule
Backbone & Qwen2.5-VL-3B-Instruct \\
Frozen revision & \texttt{66285546} \\
Adaptation & LoRA \\
LoRA rank & 32 \\
LoRA $\alpha$ & 64 \\
LoRA dropout & 0.05 \\
LoRA targets & q/k/v/o projections \\
Trainable parameters & 14.7 M \\
Vision encoder & Frozen \\
Multimodal projector & Frozen \\
Optimizer & AdamW \\
Learning rate & $1\times10^{-4}$ \\
Weight decay & 0.01 \\
Scheduler & Constant \\
Warmup & None \\
Micro-batch size & 1 \\
Gradient accumulation & 16 \\
Effective accumulation batch & 16 \\
Epochs & 2 \\
Optimizer steps & 2,656 \\
Maximum sequence length & 4,096 \\
Truncation & Right \\
Loss masking & Assistant targets only \\
Precision & bfloat16 \\
Gradient clipping & 1.0 \\
Seed & 20260914 \\
Hardware & 1$\times$ NVIDIA L40S \\
Wall-clock time & 12.9 h \\
\bottomrule
\end{tabular}
\end{table}

\paragraph{Checkpoint selection.}
The 929-prompt TRAIN monitor is evaluated at step 0, every 200 optimizer
steps, and at the final step. Monitor score is
\[
M =
A_{\mathrm{action}}
+
A_{\mathrm{toolarg}}
+
A_{\mathrm{final}}.
\]
A checkpoint becomes the new best checkpoint only when $M$ strictly exceeds
the previous best; ties retain the earlier checkpoint. The final step
(2,656) achieves the maximum score, $M=2.243$, and is therefore selected for
the raw-SFT run.

\subsection{Inference Protocol}
\label{app:inference_details}

At inference time, decoding is greedy with at most 512 newly generated tokens
per turn. Episodes are limited to 12 turns and terminate early after four
consecutive unproductive turns. Unproductive events include parse errors,
duplicate requests, and tool errors.

Malformed calls, unknown measurements, unavailable requests, and repeated
requests are handled by the frozen execution layer. An episode ending without
a valid \texttt{FINAL} answer is scored as incorrect.

The same router, evidence interface, turn limit, and error-handling rules are
used for EVA-Reason and all Tool-ON comparison models.
\subsection{Representative L3 Questions and Tool-Call Trajectories}
\label{app:qualitative_examples}

\begin{figure*}[!t]
    \centering
    \includegraphics[width=0.99\textwidth]{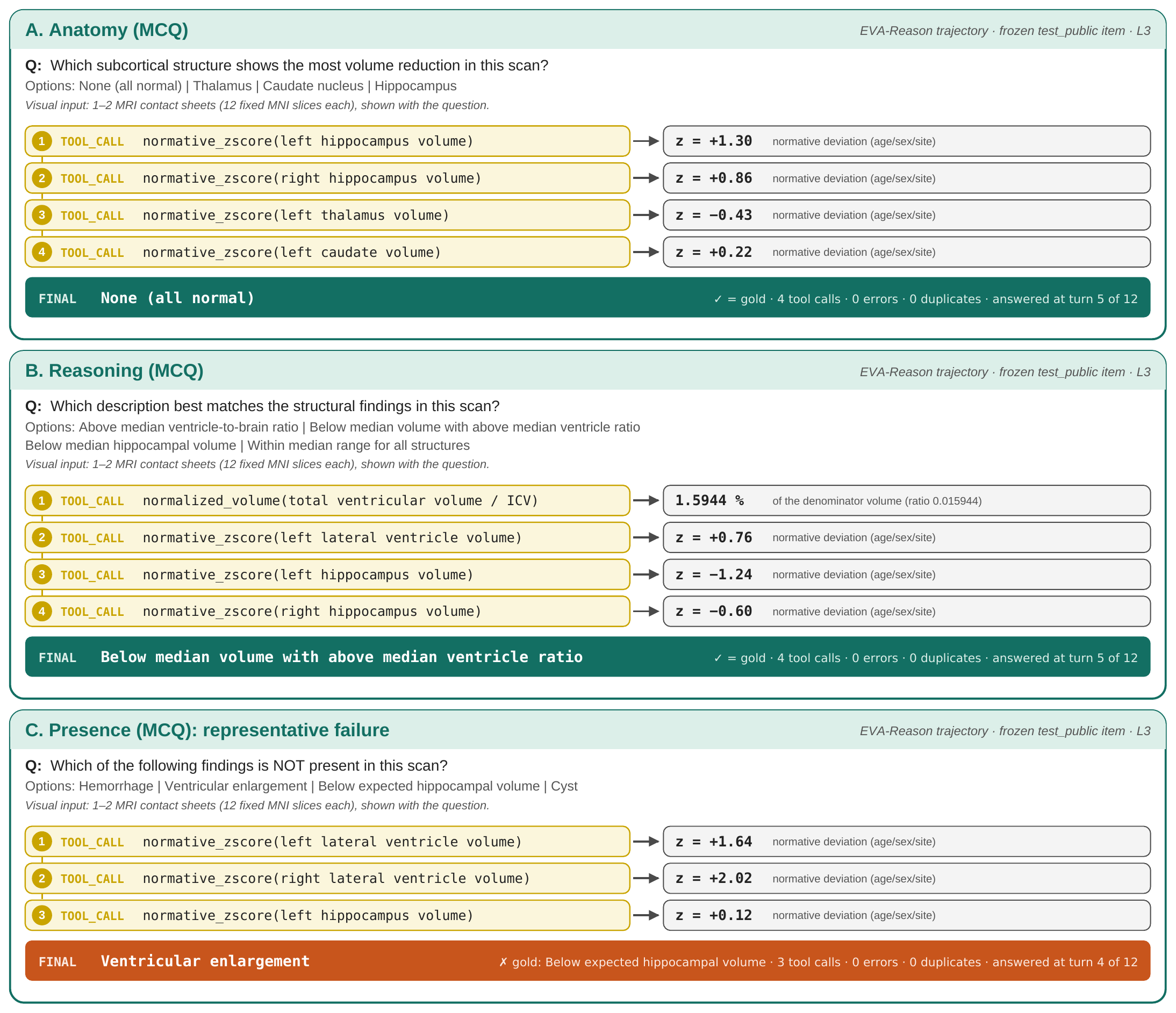}
\caption{
\textbf{Representative L3 questions and EVA-Reason tool-call trajectories
on frozen \texttt{test\_public}.}
Each panel shows the question and answer options, the exact sequence of
\texttt{TOOL\_CALL} requests and returned evidence, and the final answer.
Free-text thought fields are omitted for brevity.
Panels~A and B show correctly answered Anatomy and Reasoning trajectories,
respectively. Panel~C shows a representative Presence failure in which the
model acquires several quantitative measurements but produces an incorrect
final answer; this example is not interpreted as having sufficient measurement
coverage of all answer options.
}
    \label{fig:examples}
\end{figure*}

Figure~\ref{fig:examples} shows three representative L3 questions from the
frozen \texttt{test\_public} split together with EVA-Reason's actual
tool-call trajectories. Panels~A and B show correctly answered Anatomy and
Reasoning examples, respectively. Panel~C shows a representative Presence
failure in which the model acquires several quantitative measurements but
produces an incorrect final answer. All questions, answer options, tool calls,
returned values, and final answers are reproduced from the frozen benchmark
manifest and frozen evaluation trajectories. Free-text thought
fields are omitted from the figure for brevity.

\subsection{Model Selection and Split Integrity}
\label{app:split_integrity}

All trajectory generation, judge selection, student-state collection,
teacher labeling, paired-supervision construction, and \emph{None}-repair
generation use TRAIN items only. No validation or \texttt{test\_public} item,
subject, answer, or privileged supervision block enters model training.
Subject overlap between frozen splits is zero.

Within each SFT run, checkpoint selection uses the TRAIN-only monitor
described in Appendix~\ref{app:training_details}. Validation data are used
only for final model-variant selection.

The raw-corpus SFT model is selected based on validation performance.
After model selection, the checkpoint hash is frozen before any
\texttt{test\_public} evaluation. The selected model is then evaluated once
on the frozen \texttt{test\_public} split.

The final reported EVA-Reason model is trained with supervised fine-tuning;
no reinforcement-learning stage is used in the reported model.
\section{Additional Experimental Details}
\label{app:experimental_details}

\subsection{Evaluated Models and Frozen Versions}
\label{app:model_versions}

Table~\ref{tab:model_versions} lists the frozen model identifiers and completed
\texttt{test\_public} evaluation conditions. The same prompt is used across
models within each evaluation condition; no model-specific prompt variants are
used. API-model decoding parameters follow the frozen model registry used for
the evaluation runs.

\begin{table*}[t]
\centering
\small
\setlength{\tabcolsep}{3pt}
\caption{Frozen models and completed \texttt{test\_public} evaluation
conditions.}
\label{tab:model_versions}

\begin{tabularx}{\textwidth}{
    >{\raggedright\arraybackslash}p{0.15\textwidth}
    >{\raggedright\arraybackslash}X
    >{\raggedright\arraybackslash}p{0.14\textwidth}
    >{\raggedright\arraybackslash}p{0.20\textwidth}
    >{\centering\arraybackslash}p{0.065\textwidth}
    >{\centering\arraybackslash}p{0.065\textwidth}
}
\toprule
Model & Frozen identifier & Provider & Decoding & Tool-ON & Tool-OFF \\
\midrule

EVA-Reason &
Qwen2.5-VL-3B-Instruct@\texttt{66285546} + LoRA (\texttt{0e29de5d}) &
Local &
Greedy, 512 tok/turn &
\checkmark & -- \\

Claude Sonnet 4.6 &
\texttt{claude-sonnet-4-6} &
Vertex AI, \texttt{us-east5} &
$T{=}1$, thinking 2048, 4096 tok &
\checkmark & \checkmark \\

Claude Sonnet 5 &
\texttt{claude-sonnet-5} &
institutional API gateway &
$T{=}0$, 4096 tok &
\checkmark & \checkmark \\

Claude Opus 5 &
\texttt{claude-opus-5} &
institutional API gateway &
$T{=}0$, 4096 tok &
\checkmark & \checkmark \\

Gemini 2.5 Pro &
\texttt{gemini-2.5-pro} &
Vertex AI, \texttt{us-central1} &
$T{=}0$, thinking 2048, 4096 tok &
\checkmark & \checkmark \\

Gemini 2.5 Flash &
\texttt{gemini-2.5-flash} &
Vertex AI, \texttt{us-central1} &
$T{=}0$, thinking 2048, 4096 tok &
\checkmark & \checkmark \\

GPT-4o &
\texttt{gpt-4o} &
institutional API gateway &
$T{=}0$, 4096 tok &
\checkmark & \checkmark \\

GPT-5.5 &
\texttt{gpt-5.5} &
institutional API gateway &
Provider-default $T$, 4096 tok &
\checkmark & \checkmark \\

Llama-4 Maverick &
\texttt{meta/llama-4-maverick- 17b-128e-instruct-maas} &
Vertex AI, us-east5 &
$T{=}0$, 4096 tok &
\checkmark & \checkmark \\

MedGemma-4B-IT &
\texttt{google/medgemma-4b-it }@\texttt{290cda5e} &
Local &
Greedy, 512 tok/turn &
\checkmark & \checkmark \\

\bottomrule
\end{tabularx}
\end{table*}

All models share the same tool interface and 12-turn limit, but inference
compute is not matched across providers. Claude Sonnet~4.6 uses extended
thinking with a 2,048-token budget and provider-required $T=1$;
Gemini~2.5 Pro/Flash use \texttt{thinkingBudget}=2048; Sonnet~5 and
Opus~5 gateway runs do not request extended thinking; and GPT-5.5 omits
temperature, leaving the provider default. EVA-Reason and MedGemma use greedy
decoding with at most 512 new tokens per turn, whereas API models allow up
to 4,096.

\subsection{Evaluation Inputs and Protocol}
\label{app:evaluation_prompt}

For every benchmark item, all models receive the same frozen MRI PNG input or
inputs, question text, answer options when applicable, cohort, and disclosed
age. The age representation follows the benchmark's frozen age policy,
including the rounded-age caveat when applicable.

Sex and site are not directly included in the benchmark evaluation prompt.
In the Tool-ON condition, they may be obtained only by calling
\texttt{subject\_context}. The separate visual-representation probe in
Appendix~\ref{app:visual_probe} uses a different direct-generation protocol
and should not be conflated with the benchmark evaluation.

In Tool-ON, the model additionally receives the canonical tool schemas,
evidence accumulated so far, and the current turn counter. The common system
protocol is the one reproduced in
Appendix~\ref{app:orchestrator_prompt}. All Tool-ON models share the same:
\begin{itemize}
    \item semantic router and quantitative backend;
    \item cohort-specific availability mask;
    \item maximum of 12 interaction turns;
    \item termination after four consecutive unproductive turns;
    \item handling of malformed, duplicate, unknown, and unavailable calls;
    and
    \item rule that an episode ending without a valid \texttt{FINAL} answer
    is incorrect.
\end{itemize}

Tool-OFF uses a direct-answer protocol requiring a single
\texttt{FINAL} JSON response.

Model-visible evaluation state is constructed from an explicit allow-list.
The gold answer, benchmark category, hidden rule, evidence audit, and
sufficiency labels are maintained separately and are never rendered into an
evaluation-time model prompt.

\subsection{Frozen Evaluation Set}
\label{app:test_composition}

\begin{table}[t]
\centering
\small
\caption{Composition of the frozen \texttt{test\_public} split.}
\label{tab:test_composition}
\begin{tabular}{lr}
\toprule
Items & 1,283 \\
Unique subjects & 590 \\
Yes--No & 517 \\
Multiple-choice & 422 \\
Open-ended & 344 \\
\midrule
Closed-form scored items & 939 \\
\quad L1 & 373 \\
\quad L2 & 341 \\
\quad L3 & 225 \\
\midrule
L3 Anatomy & 57 \\
L3 Reasoning & 93 \\
L3 Presence & 75 \\
L3 with \emph{None} gold option & 49 \\
L3 multiple-choice / Yes--No & 199 / 26 \\
L3 sufficiency-scorable & 200 \\
\bottomrule
\end{tabular}
\end{table}

Open-ended items are executed but are not included in the reported
closed-form accuracy. Overall normalized exact-match accuracy therefore uses 939 items,
and L3 accuracy uses 225 items. Family-level L3 accuracies use their
corresponding denominators in Table~\ref{tab:test_composition}.

Reach-sufficiency uses only the 200 L3 items whose question form admits a
finite measurable evidence requirement. The remaining 25 L3 items are
unscorable for this metric and are excluded from its denominator.

\paragraph{Benchmark-label provenance.}
The L3 labels are inherited unchanged from the frozen NeuroQA benchmark.
Quantitative question forms use cohort-level rules applied to
FreeSurfer-derived quantities; PCNtoolkit normative z-scores are not used
to generate labels, and hidden benchmark thresholds and rules are not exposed
to evaluated models. For the 41 L3 ``NOT present'' items, gold answers are generated only from
measurable rule-derived findings. Non-quantitative options such as hemorrhage,
cyst, tumor mass, and cortical malformation may appear in the option set but
are never assigned as gold by benchmark construction.

\begin{table}[t]
\centering\small
\caption{L3 question forms in frozen \texttt{test\_public} (225 closed-form items). Numeric
slots (subject age) are shown as $n$. Option sets are fixed per form; the \emph{None} /
``no significant findings'' option is the gold answer on 49 items.}
\label{tab:l3_forms}
\begin{tabular}{@{}llp{8.2cm}r@{}}
\toprule
Category & Format & Question form & $n$ \\
\midrule
Anatomy   & MCQ & Which subcortical structure in this scan shows the most volume deviation from expected range? & 47 \\
Anatomy   & MCQ & Which subcortical structure shows the most volume reduction in this scan? & 9 \\
Anatomy   & Y/N & Are the ventricles normal in size relative to brain size in this scan? & 1 \\
\addlinespace
Presence  & MCQ & Which of the following findings is NOT present in this scan? & 41 \\
Presence  & MCQ & Which of the following findings is present in this scan? & 21 \\
Presence  & MCQ & Which best describes the structural findings in this scan? & 2 \\
Presence  & Y/N & Does this subject's brain show any structural deviations from age-related changes (subject age: $n$)? & 11 \\
\addlinespace
Reasoning & MCQ & Which description best matches the structural findings in this scan? & 70 \\
Reasoning & MCQ & Which structural pattern best describes the findings in this scan? & 9 \\
Reasoning & Y/N & Are there any structural findings that deviate from what is expected for a subject of this age (subject age: $n$)? & 8 \\
Reasoning & Y/N & Are there any structural patterns consistent with findings that may suggest mild cognitive impairment (MCI) in this subject? & 4 \\
Reasoning & Y/N & Are there any structural abnormalities that suggest atypical development for a $n$-year-old subject? & 2 \\
\bottomrule
\end{tabular}
\end{table}
Table~\ref{tab:l3_forms} lists the twelve L3 question forms and their
frequencies; multiple-choice forms draw from fixed option sets.
\subsection{Scoring Rules}
\label{app:statistics_scoring}

\paragraph{Normalized exact-match scoring.}
Predictions and answer options are normalized by lower-casing, removing a
leading option-letter prefix such as ``B)'', and normalizing punctuation and
whitespace. A prediction is correct only when its normalized form equals the
normalized gold option.

A bare \emph{None} response is mapped to an option beginning with
\emph{None} when exactly one such option exists; this mapping is independent
of which option is gold. Yes--No and multiple-choice questions otherwise use
the same exact normalized matching rule. Additional explanatory text,
paraphrases, and bare option letters are incorrect. Missing or malformed
\texttt{FINAL} outputs are also incorrect.

No predictions are manually corrected. Applying the normalization operations
above leaves all reported frozen \texttt{test\_public} accuracies unchanged.

\paragraph{Option-prefix sensitivity scoring.}
As a secondary sensitivity analysis, a response is also counted correct when
its normalized text begins with the complete normalized text of exactly one
answer option and that option is the gold answer. Extra trailing text is
therefore tolerated, whereas a bare option letter or paraphrase remains
incorrect. The rule is applied identically to every model.

This scoring change particularly affects Claude Opus 5, whose L3 accuracy
changes from 43.1\% under normalized exact-match scoring to 87.1\% under option-prefix scoring, with overall accuracy changing from 75.4\% to 95.8\%.
Claude Sonnet 5 increases by 4.0 percentage points on L3. The corresponding
change is at most 0.4 percentage points for Claude Sonnet 4.6, GPT-4o, and
MedGemma-4B-IT, while the remaining evaluated models, including EVA-Reason,
are unchanged.

\subsection{Statistical Tests}
\label{app:statistics}

All accuracy comparisons are paired because models are evaluated on the same
frozen items. At the item level, let $b$ denote the number of items answered
correctly only by the first model and $c$ the number answered correctly only
by the second. We use the exact two-sided McNemar test,
\[
p =
\min\left\{
1,\,
2P\left[
X\leq\min(b,c)
\right]
\right\},
\qquad
X\sim\mathrm{Binomial}(b+c,\tfrac12).
\]
Items for which the two models have the same correctness outcome do not
contribute to the discordant-pair statistic.

Because multiple questions can originate from the same subject, we also
perform cluster-aware inference. For confidence intervals, subjects are
sampled with replacement for 4,000 bootstrap resamples using fixed seed 0,
with all scored questions belonging to each sampled subject retained together.
The 2.5th and 97.5th percentiles of the paired accuracy-difference
distribution form the 95\% subject-cluster confidence interval. The L3
evaluation contains 225 questions from 162 unique subjects, with a mean of
1.39 and a maximum of 5 L3 questions per subject.

For cluster-aware significance testing, we use a two-sided paired sign-flip
test over subject-level summed accuracy differences with 20,000 Monte Carlo
sign flips. Subject-cluster and item-level analyses yield the same significance
conclusions for the headline comparisons.

In the secondary item-level analysis, family-wise error across the nine
EVA-Reason versus Tool-ON comparisons is controlled using the Holm procedure;
all nine remain significant after adjustment.

For completeness, paired item-level bootstrap intervals are also computed
using 4,000 resamples with fixed seed 0. Confidence intervals are reported for
paired accuracy differences rather than individual absolute accuracies.

\subsection{Behavioral Metrics}
\label{app:behavioral_metrics}

\paragraph{Answer rate.}
The fraction of evaluated episodes that terminate with a valid
\texttt{FINAL} response.

\paragraph{Reach-sufficiency.}
The fraction of the 200 sufficiency-scorable L3 episodes in which the
collected evidence reaches $C(s)=1$ under the frozen sufficiency audit
(Appendix~\ref{app:sufficiency}). Only successfully executed, non-errored
evidence contributes. Because emitting \texttt{FINAL} terminates an episode,
sufficiency must be reached before termination.

\paragraph{Tool calls.}
The number of \texttt{TOOL\_CALL} actions emitted by the model, including
calls that subsequently return an execution error or duplicate a previous
request.

\paragraph{Redundant calls.}
The number of \texttt{TOOL\_CALL} actions minus the number of distinct calls
in the episode, i.e. exact repeats of an earlier request.

\paragraph{Tool and backend errors.}
Tool errors are calls whose execution returns an error through the evidence
interface. Backend errors refer to transport- or provider-level execution
failures tracked separately by the evaluation system.

\paragraph{Unproductive stops.}
Episodes terminated by the frozen four-consecutive-unproductive-turn rule
rather than by a valid \texttt{FINAL} response.

Unless otherwise stated, behavioral summaries in the main results are
computed over the 225 closed-form L3 episodes; reach-sufficiency uses the
200-item scorable subset defined above.

\subsection{Test-Set Integrity}
\label{app:test_integrity}

The final EVA-Reason checkpoint is selected before
\texttt{test\_public} evaluation and its checkpoint hash is frozen. The
selected final model is evaluated once on \texttt{test\_public}; no test
result is used for checkpoint or model-variant selection.

All comparison models are evaluated on the same frozen test items and
associated MRI images. Incomplete frontier runs are excluded rather than
combined with completed test results. Model development, supervision
construction, and validation-based variant selection are described in
Appendix~\ref{app:split_integrity}.

\section{Additional Results}
\label{app:additional_results}

\subsection{Full Tool-ON Comparison}
\label{app:full_tool_on}

Table~\ref{tab:full_tool_on} reports the complete Tool-ON comparison on the
frozen \texttt{test\_public} split. All models are evaluated on the same
939 closed-form items, including 225 L3 questions. Normalized exact-match scoring
is used throughout this table. Paired differences are EVA-Reason minus the
comparison model on the 225 L3 items. The confidence intervals reported below are paired item-level bootstrap
intervals (4,000 resamples); the corresponding $p$-values are from exact
two-sided item-level McNemar tests.

\begin{table*}[t]
\centering
\small
\caption{
Frozen Tool-ON \texttt{test\_public} results under normalized exact-match scoring.
$\Delta$L3 denotes EVA-Reason minus the comparison model on the 225 L3 items.
$p$-values shown in this table are from exact two-sided item-level McNemar
tests; subject-level cluster-aware inference is reported in the main text
and Appendix~\ref{app:statistics}.
}
\label{tab:full_tool_on}
\begin{tabular}{lrrrr}
\toprule
Model & Overall & L3 & $\Delta$L3 vs.\ EVA & $p$ \\
\midrule
EVA-Reason (3B, local) & 96.4 & 89.3 & -- & -- \\
Claude Sonnet 5        & 93.6 & 80.0 & +9.3  & 0.0031 \\
Gemini 2.5 Pro         & 94.2 & 79.6 & +9.8  & 0.0026 \\
GPT-5.5                & 94.1 & 79.1 & +10.2 & 0.0014 \\
Claude Sonnet 4.6      & 93.0 & 75.6 & +13.8 & $<0.0001$ \\
Gemini 2.5 Flash       & 88.1 & 61.8 & +27.6 & $<0.0001$ \\
Claude Opus 5          & 75.4 & 43.1 & +46.2 & $<0.0001$ \\
Llama-4 Maverick       & 73.7 & 32.4 & +56.9 & $<0.0001$ \\
MedGemma-4B-IT         & 42.7 & 31.6 & +57.8 & $<0.0001$ \\
GPT-4o                 & 72.9 & 24.9 & +64.4 & $<0.0001$ \\
\bottomrule
\end{tabular}
\end{table*}

For the four comparison models with the highest normalized exact-match L3 accuracy, EVA-Reason exceeds Claude Sonnet 5 by 9.3 L3 percentage points
(95\% CI [$+3.6,+15.1$], $p=0.0031$), Gemini 2.5 Pro by 9.8 points
([$+3.6,+15.6$], $p=0.0026$), GPT-5.5 by 10.2 points
([$+4.4,+16.0$], $p=0.0014$), and Claude Sonnet 4.6 by 13.8 points
([$+7.6,+20.0$], $p<0.0001$).

Option-prefix scoring sensitivity, including the large formatting
effect for Claude Opus 5, is reported in
Appendix~\ref{app:strict_lenient}.
\subsection{L3 Performance by Question Family}
\label{app:l3_family_results}

Table~\ref{tab:l3_families} decomposes normalized exact-match L3 accuracy by
question family. The 225 L3 items contain 57 Anatomy, 93 Reasoning, and
75 Presence questions.

\begin{table*}[t]
\centering
\small
\caption{Normalized exact-match L3 accuracy (\%) by question family.}
\label{tab:l3_families}
\begin{tabular}{lrrr}
\toprule
Model & Anatomy & Reasoning & Presence \\
\midrule
EVA-Reason          & 100.0 & 81.7 & 90.7 \\
Claude Sonnet 5     & 68.4  & 86.0 & 81.3 \\
Gemini 2.5 Pro      & 49.1  & 91.4 & 88.0 \\
GPT-5.5             & 70.2  & 88.2 & 74.7 \\
Claude Sonnet 4.6   & 49.1  & 83.9 & 85.3 \\
Gemini 2.5 Flash    & 24.6  & 75.3 & 73.3 \\
Llama-4 Maverick    & 7.0   & 51.6 & 28.0 \\
MedGemma-4B-IT      & 8.8   & 29.0 & 52.0 \\
GPT-4o              & 10.5  & 44.1 & 12.0 \\
\bottomrule
\end{tabular}
\end{table*}

EVA-Reason's largest remaining family-level error concentration is on Reasoning
questions, where Gemini 2.5 Pro (91.4\%), GPT-5.5 (88.2\%), and
Claude Sonnet 5 (86.0\%) exceed EVA-Reason (81.7\%).

Claude Opus 5 is omitted from Table~\ref{tab:l3_families} because its
normalized exact-match scores are strongly affected by the output-format behavior
described in Appendix~\ref{app:strict_lenient}; its aggregate strict and
uniform-lenient results are reported there.

\paragraph{Sensitivity to the ``NOT present'' benchmark convention.}
To test whether the L3 comparisons are driven by the 41 Presence items whose
gold answers follow the benchmark's ``NOT present'' construction, we repeat
the analysis after excluding this entire question form. On the remaining
184 L3 items, EVA-Reason achieves 90.2\% accuracy, compared with 82.6\% for
Claude Sonnet~5, 77.7\% for Gemini~2.5 Pro, 78.3\% for GPT-5.5, and 76.1\%
for Claude Sonnet~4.6. The corresponding EVA-Reason gaps remain significant
under the primary subject-level analysis: +7.6 points
(95\% CI [$+1.7,+13.7$], $p=0.0191$), +12.5
([$+6.4,+18.6$], $p=0.00025$), +12.0
([$+6.1,+18.4$], $p=0.00020$), and +14.1
([$+7.9,+20.5$], $p=0.00010$), respectively. On the excluded form itself,
EVA-Reason achieves 85.4\% accuracy, compared with 87.8\% for Gemini~2.5 Pro
and 82.9\% for GPT-5.5. Together with the exclusion analysis, this shows that
EVA-Reason's overall L3 advantage is not driven by this benchmark convention.

\subsection{Normalized Exact-Match versus Option-Prefix Scoring}
\label{app:strict_lenient}

Normalized exact-match scoring requires the normalized prediction to exactly equal
the normalized gold option. Some models, most notably Claude Opus 5, append
measured values to the selected option text. We therefore perform a secondary
uniform sensitivity analysis in which a prediction is counted correct when it
begins with the complete normalized text of exactly one option and that option
is the gold answer. The same rule is applied to every model.

\begin{table*}[t]
\centering
\small
\caption{
Normalized exact-match versus option-prefix accuracy (\%).
The lenient rule is a secondary sensitivity analysis; normalized exact-match
scoring remains the primary evaluation.
}
\label{tab:strict_lenient}
\begin{tabular}{lcc}
\toprule
Model & Overall exact / prefix & L3 exact / prefix \\
\midrule
EVA-Reason          & 96.4 / 96.4 & 89.3 / 89.3 \\
Claude Sonnet 5     & 93.6 / 94.8 & 80.0 / 84.0 \\
Gemini 2.5 Pro      & 94.2 / 94.2 & 79.6 / 79.6 \\
GPT-5.5             & 94.1 / 94.1 & 79.1 / 79.1 \\
Claude Sonnet 4.6   & 93.0 / 93.1 & 75.6 / 76.0 \\
Gemini 2.5 Flash    & 88.1 / 88.1 & 61.8 / 61.8 \\
Claude Opus 5       & 75.4 / 95.8 & 43.1 / 87.1 \\
Llama-4 Maverick    & 73.7 / 73.7 & 32.4 / 32.4 \\
MedGemma-4B-IT      & 42.7 / 42.8 & 31.6 / 32.0 \\
GPT-4o              & 72.9 / 73.1 & 24.9 / 25.3 \\
\bottomrule
\end{tabular}
\end{table*}

Claude Opus 5 changes most strongly under the uniform rule, from 43.1\% to
87.1\% on L3 and from 75.4\% to 95.8\% overall. Under this sensitivity
analysis, EVA-Reason exceeds Opus 5 by only 2.2 L3 percentage points
(95\% CI [$-3.1,+7.6$], $p=0.52$), and the difference is not statistically
significant.

Claude Sonnet 5 rises from 80.0\% to 84.0\% on L3. At that point its gap to
EVA-Reason is 5.3 points
(95\% CI [$-0.0,+10.7$], $p=0.088$) and is also not statistically
significant. EVA-Reason, Gemini 2.5 Pro, GPT-5.5, Gemini 2.5 Flash, and
Llama-4 Maverick are unchanged, while the remaining models change by at most
0.4 L3 percentage points.


\subsection{Tool-ON versus Tool-OFF}
\label{app:tool_access_results}

All nine comparison models have complete matched Tool-OFF and Tool-ON
evaluations on the same frozen \texttt{test\_public} items.
Table~\ref{tab:tool_access} reports normalized exact-match accuracy and paired
Tool-ON minus Tool-OFF differences.

\begin{table*}[t]
\centering
\scriptsize
\setlength{\tabcolsep}{3pt}
\caption{
Matched Tool-OFF and Tool-ON \texttt{test\_public} evaluations
(939 closed items / 225 L3), under normalized exact-match scoring.
$\Delta$ denotes Tool-ON minus Tool-OFF.
Confidence intervals are paired item-level bootstrap intervals and $p$-values
are from exact two-sided McNemar tests.
Answer rates are over the 939 closed items; reach-sufficiency and calls are
Tool-ON L3 quantities, with reach evaluated over the 200 scorable L3 items.
}
\label{tab:tool_access}
\begin{tabular}{lrrrrrrcrrr}
\toprule
Model &
OFF ov. &
ON ov. &
$\Delta$ ov. &
OFF L3 &
ON L3 &
$\Delta$L3 [95\% CI] &
$p$ &
Overall AR ON/OFF &
Reach ON &
Calls ON \\
\midrule

Claude Sonnet 5 &
54.1 & 93.6 & +39.5 &
43.6 & 80.0 &
+36.4 [$+29.3,+43.6$] &
$<0.0001$ &
100/100 &
2.0 &
2.78 \\

GPT-5.5 &
57.5 & 94.1 & +36.6 &
53.3 & 79.1 &
+25.8 [$+16.9,+34.2$] &
$<0.0001$ &
100/100 &
58.0 &
3.80 \\

Gemini 2.5 Pro &
56.1 & 94.2 & +38.1 &
56.0 & 79.6 &
+23.6 [$+16.4,+31.1$] &
$<0.0001$ &
99.7/99.7 &
81.5 &
5.04 \\

Claude Sonnet 4.6 &
51.8 & 93.0 & +41.2 &
55.1 & 75.6 &
+20.4 [$+13.3,+28.0$] &
$<0.0001$ &
100/100 &
31.0 &
3.61 \\

Gemini 2.5 Flash &
57.2 & 88.1 & +30.9 &
56.4 & 61.8 &
+5.3 [$-4.4,+15.6$] &
0.33 &
98.3/97.8 &
73.5 &
4.91 \\

Llama-4 Maverick &
46.8 & 73.7 & +26.9 &
36.9 & 32.4 &
$-4.4$ [$-11.1,+1.8$] &
0.24 &
96.9/100 &
27.5 &
7.25 \\

MedGemma-4B-IT &
51.9 & 42.7 & $-9.2$ &
40.9 & 31.6 &
$-9.3$ [$-17.3,-1.3$] &
0.031 &
88.7/99.9 &
0.0 &
1.57 \\

Claude Opus 5 &
51.9 & 75.4 & +23.5 &
53.8 & 43.1 &
$-10.7$ [$-19.1,-1.8$] &
0.021 &
100/86.4 &
35.0 &
3.66 \\

GPT-4o &
49.6 & 72.9 & +23.3 &
36.4 & 24.9 &
$-11.6$ [$-19.1,-4.0$] &
0.0043 &
82.6/99.8 &
31.0 &
4.56 \\

\bottomrule
\end{tabular}
\end{table*}

Tool-OFF L3 accuracy ranges from 36.4\% for GPT-4o to 56.4\% for
Gemini 2.5 Flash. Four models show statistically significant positive L3
effects from quantitative evidence access: Claude Sonnet 5
($+36.4$ points), GPT-5.5 ($+25.8$), Gemini 2.5 Pro ($+23.6$), and
Claude Sonnet 4.6 ($+20.4$). Their Tool-ON L3 accuracies range from
75.6\% to 80.0\%.

Gemini 2.5 Flash ($+5.3$, $p=0.33$) and Llama-4 Maverick
($-4.4$, $p=0.24$) show no statistically significant L3 change.
MedGemma-4B-IT declines by 9.3 points
(95\% CI [$-17.3,-1.3$], $p=0.031$), and GPT-4o declines by
11.6 points ([$-19.1,-4.0$], $p=0.0043$).

Claude Opus 5 requires separate interpretation because of output formatting.
Its Tool-OFF answer rate is 86.4\%: 128 of 939 direct responses are not
parseable \texttt{FINAL} objects. Under normalized exact-match scoring its L3
result changes from 53.8\% Tool-OFF to 43.1\% Tool-ON. Under the
option-prefix sensitivity rule, however, its Tool-ON L3 accuracy is 87.1\%
versus 53.8\% Tool-OFF, a gain of 33.3 points ($p<0.0001$). Its apparent decline under exact-match scoring is therefore attributable to
output-format sensitivity; it disappears under option-prefix sensitivity
scoring.
 
\subsection{Matched Supervised and Static-Evidence Controls}
\label{app:direct_sft}

To distinguish gains from evidence-acquisition training from those obtainable
through supervised adaptation alone, we train a matched Direct-SFT control
using Qwen2.5-VL-3B-Instruct. The control uses the same
frozen backbone revision (\texttt{66285546}), LoRA configuration
($r=32$, $\alpha=64$, dropout 0.05 on q/k/v/o projections), optimizer and
learning rate, two-epoch schedule, 4,096-token context length,
assistant-only loss, random seed, and frozen vision encoder and multimodal
projector as EVA-Reason (Appendix~\ref{app:training_details}).

Training uses the same 9,437 TRAIN items, with one example per item. Each
input contains the same MRI contact sheet(s), question, answer options when
present, cohort, and disclosed age as the Tool-OFF condition. The target is
only the gold final answer, represented as
\texttt{{"action":"FINAL","answer":<gold>}}. The control receives no tool
schema, quantitative evidence, \texttt{TOOL\_CALL} supervision, teacher
trajectory, or evidence-acquisition supervision.

Checkpoint selection uses an item-disjoint 5\% TRAIN monitor and never uses
\texttt{test\_public}. The selected checkpoint is step 1080 of 1,122
(monitor accuracy 0.705). It is then evaluated once on the same frozen
\texttt{test\_public} split under normalized exact-match scoring.

We additionally train a matched static relevant-evidence control using the
same Qwen2.5-VL-3B-Instruct backbone, TRAIN split, LoRA configuration,
optimization, and training schedule. A frozen deterministic mapping derives
relevant measurable concepts from the question and answer options only,
without access to the gold answer, hidden benchmark rule, or test labels.
Available measurements for those concepts are supplied upfront in a single
prompt. The model receives no tool-calling or multi-turn supervision and
produces only a final answer. The selected checkpoint is step 880
(monitor accuracy 0.955).

\begin{table*}[t]
\centering
\small
\caption{Matched supervised and static-evidence controls on frozen
\texttt{test\_public}.}
\label{tab:direct_sft}
\begin{tabular}{lccccccc}
\toprule
Model & Overall & L1 & L2 & L3 & Anatomy & Reasoning & Presence \\
\midrule
Direct-SFT &
64.5 & 43.2 & 76.2 & 82.2 & 86.0 & 73.1 & 90.7 \\

Static Relevant-Evidence &
94.6 & 97.6 & 95.0 & 88.9 & 98.2 & 75.3 & 98.7 \\

EVA-Reason &
96.4 & 98.7 & 98.5 & 89.3 & 100.0 & 81.7 & 90.7 \\

Full-Evidence &
97.7 & 97.3 & 100.0 & 94.7 & 98.2 & 89.2 & 98.7 \\
\bottomrule
\end{tabular}
\end{table*}

The static relevant-evidence control reaches 94.6\% overall and 88.9\% L3
accuracy while receiving 1.9 scalar evidence values per item on average (3.4 on L3); for 75/939 items the mapping yields no measurement and the control answers from the image and question alone. EVA-Reason reaches 96.4\% overall and 89.3\% L3 while selecting
its evidence autonomously. The paired L3 difference
(EVA-Reason minus the static relevant-evidence control) is +0.4 points
(95\% subject-cluster CI [$-4.8,+5.7$], subject-level sign-flip $p=1.00$).
The corresponding overall difference (EVA-Reason minus control) is +1.8 points
(95\% subject-cluster CI [$+0.2,+3.5$], $p=0.036$).
On L3, the two models disagree on 33 items: 17 are correct only for
EVA-Reason and 16 only for Static Relevant-Evidence. Among the 17 EVA-only successes, 16 include calls outside the prespecified
static plan, and in nine cases those calls add a required concept under the
frozen audit. Conversely, among the 16 Static-only successes, EVA-Reason
fails to reach audit sufficiency in 12.

The Full-Evidence condition supplies all successfully available evidence
upfront and reaches 97.7\% overall and 94.7\% L3 accuracy. It exposes
138.2 scalar values per closed-form item on average and 138.6 per L3 item,
compared with 2.5 and 3.5, respectively, for EVA-Reason. Here a scalar value
is one numeric or context field printed in the evidence block, rather than
one canonical measurement key or tool call. Derived tools can therefore
contribute multiple values: for example, a successful laterality request
prints left, right, smaller-side, and asymmetry-index values, while normative
and normalized variants can re-express measurements already available in raw
form. Subject-context fields are also counted. This comparison highlights the
compact evidence subset selected by EVA-Reason relative to exhaustive static
exposure. The low Direct-SFT L1 accuracy is concentrated in quantitative lookup
questions. All 373 L1 items are marked by the frozen benchmark metadata as
requiring a FreeSurfer-derived measurement, and 336/373 are Measurement
questions. Direct-SFT answers only 129/336 (38.4\%) of these correctly,
whereas EVA-Reason answers 333/336 (99.1\%). In contrast, Direct-SFT reaches
32/37 (86.5\%) on the remaining L1 items. This pattern indicates that direct
supervision can exploit answer and template regularities but does not recover
the quantitative values required by the benchmark's measurement questions.

Replacing the MRI input with a constant blank image produces little change
for Direct-SFT: overall accuracy changes from 64.5\% to 63.2\%, L1 remains
43.2\%, L2 changes from 76.2\% to 73.6\%, and L3 from 82.2\% to 80.4\%.
None of the matched changes is statistically significant. This indicates that
most Direct-SFT performance is sustained by question, option, and template
regularities rather than informative image content. This blank-image control
is distinct from the image-omission protocol in
Appendix~\ref{app:noimage}, which removes the image entirely rather than
replacing it with a blank input. Option-prefix scoring does not change the Direct-SFT L3 result (185/225).

A TRAIN-only per-template majority baseline reaches 74.7\% on L3, confirming
strong answer-structure priors in this subset. Direct-SFT reaches 82.2\%,
but 163 of its 185 correct L3 predictions are majority-label answers. On the
57 L3 items whose gold answer differs from the TRAIN-derived template
majority, Direct-SFT achieves 38.6\% (22/57), whereas EVA-Reason reaches
68.4\% (39/57). Thus, EVA-Reason's advantage is concentrated on cases where
template-level answer priors are insufficient.

\paragraph{Trained one-shot selector and supervision ablation.}
We trained a One-Shot selector with the same backbone, LoRA configuration, optimizer, seed, and tool interface as EVA-Reason. Its supervision is derived from the same judge-selected teacher trajectories, each collapsed into a single batch request; at inference it requests all measurements in one batch, observes the returned values, and answers, with no intermediate feedback. We also trained a teacher-only EVA-Reason on the 18,978 judge-selected trajectory rows alone (no student-state, paired, or None-repair rows), with identical configuration and TRAIN-monitor checkpoint selection. Each model was evaluated once on \texttt{test\_public}.

\begin{table}[h]
\centering\small
\caption{One-shot selector and supervision ablation on frozen \texttt{test\_public} (accuracy, \%).}
\label{tab:oneshot_ablation}
\begin{tabular}{lccccccc}
\toprule
Model & Overall & L3 & Anat. & Reason. & Pres. & Values/L3 & Requests/L3 \\
\midrule
EVA-Reason (full recipe) & 96.4 & 89.3 & 100.0 & 81.7 & 90.7 & 3.5 & 3.30 \\
EVA-Reason, teacher-only & 96.5 & 91.6 & 91.2 & 88.2 & 96.0 & 3.61 & 3.57 \\
One-Shot Selector & 95.0 & 84.9 & 80.7 & 81.7 & 92.0 & 2.97 & 2.84 \\
\bottomrule
\end{tabular}
\end{table}

EVA-Reason exceeds the One-Shot selector by 4.4 L3 points (95\% subject-cluster CI [$-0.9,+9.9$], Holm-adjusted $p=0.15$). The teacher-only variant differs from the full recipe by $+2.2$ L3 points (CI [$-2.3,+6.6$], not significant), so judge-selected trajectories alone suffice for the reported accuracy on this benchmark; the full-recipe model remains EVA-Reason because it was selected before test evaluation. One possible explanation is that the auxiliary rows target specific acquisition failures rather than aggregate accuracy; the full model shows higher reach-sufficiency (38.0\% vs.\ 31.0\%) and Anatomy accuracy (100.0\% vs.\ 91.2\%), reported descriptively. Trained from the same teacher-trajectory source, the teacher-only sequential model exceeds the One-Shot selector by 6.7 L3 points (CI [$+1.8,+11.6$]; sign-flip $p=0.014$, Holm-adjusted across the two one-shot comparisons $0.028$). Both have the same tools; the sequential model acquires 3.61 values per L3 item and the one-shot selector 2.97, so this is a supervision-matched rather than a budget-matched comparison. The One-Shot selector also scores well above the open-loop intervention (76.9\%, Appendix~\ref{app:evidence_intervention}).

\subsection{Evidence-Feedback Interventions}
\label{app:evidence_intervention}

We test whether EVA-Reason's predictions depend on the quantitative values
returned by the evidence interface rather than only on its learned acquisition
pattern. For each L3 episode, returned values are replaced with values from
another subject in the same cohort while preserving the requested measurement
identity.

In the frozen-replay condition, the original tool-call sequence is held fixed
and only the returned values are replaced. L3 accuracy decreases from 89.3\%
to 69.8\%; 64/225 (28.4\%) answers change, including 51/201 (25.4\%) of
originally correct answers. Overall accuracy decreases from 96.4\% to 61.0\%.

In the live condition, the model may adapt subsequent tool choices after
observing the perturbed evidence. L3 accuracy is 70.2\%, overall accuracy is
61.2\%, and 62/225 (27.6\%) L3 answers change; 51/201 (25.4\%) originally
correct answers become incorrect. The close agreement between the frozen-replay
and live interventions shows that EVA-Reason's predictions depend strongly on
the returned quantitative values rather than only on the acquisition sequence.

The trained one-shot selector of Appendix~\ref{app:direct_sft} (84.9\% L3) is the primary nonsequential comparison; the open-loop intervention below is a secondary test on the EVA-Reason checkpoint and is not a matched trained baseline.
\paragraph{Open-loop evidence acquisition.}
We next isolate the role of intermediate evidence feedback using the same
frozen EVA-Reason checkpoint. During acquisition, requested measurements are
executed normally but their values are withheld; the model receives only an
acknowledgment of each request. After acquisition terminates, all successfully
acquired values are revealed together and the model produces a final answer
with further tool calls disabled.

Withholding intermediate feedback reduces L3 accuracy from 89.3\% (201/225)
to 76.9\% (173/225), a difference of $-12.4$ points
(95\% subject-cluster CI [$-16.9,-7.6$], subject-level sign-flip
$p=5\times10^{-5}$; exact McNemar $p=2.5\times10^{-5}$).
Final answers change on 49/225 (21.8\%) items. Open-loop acquisition exposes
4.80 scalar values per item, compared with 3.5 for standard EVA-Reason, yet
the requested measurement sets have mean Jaccard similarity 0.709 and are
identical on only 29.3\% of items.

Withholding feedback also changes acquisition behavior: 35.1\% of episodes terminate through the unproductive-turn rule and 30.3\% of attempted calls repeat an already requested measurement identity. Episodes that stop early with a FINAL action reach 72.2\% L3 accuracy (104/144), whereas those that continue to the unproductive-turn limit reach 86.1\% (68/79), suggesting that without feedback the policy tends to stop prematurely. We therefore treat this as
an intervention on sequential feedback rather than a matched one-shot
baseline. Among the 68 items with the same successfully acquired measurement
set as standard EVA-Reason, the accuracy gap is smaller
(92.6\% vs.\ 88.2\%; $+4.4$ points, 95\% subject-cluster CI
[$-1.5,+11.6$], McNemar $p=0.375$). Together, these results indicate that
intermediate evidence feedback primarily affects subsequent evidence selection
and stopping rather than only final integration given a fixed evidence set.
\subsection{Visual-Input Sensitivity}
\label{app:noimage}

To isolate the contribution of the rendered MRI input, we repeat the frozen
\texttt{test\_public} evaluation with the image omitted entirely while keeping
all remaining inputs and protocol components unchanged. The question, answer
options, subject context, tool schemas, semantic router, quantitative backend,
12-turn interaction protocol, model-specific decoding configuration, and
normalized exact-match scoring are identical to the corresponding MRI condition.
No blank-image replacement or missing-image instruction is introduced.

Table~\ref{tab:noimage_toolon} reports the primary Tool-ON sensitivity
analysis. For EVA-Reason and the four strongest Tool-ON comparison models,
removing the image produces no statistically detectable L3 decrease.
EVA-Reason remains at 89.3\% L3 accuracy; Claude Sonnet~5 and Gemini~2.5 Pro
are numerically higher without the image, while GPT-5.5 and Claude
Sonnet~4.6 change by less than two percentage points. Thus, the limited
dependence on the rendered MRI is not specific to EVA-Reason: when explicit
quantitative measurements can be requested, several models rely primarily on
the evidence interface rather than on direct visual input.

\begin{table*}[t]
\centering
\small
\setlength{\tabcolsep}{4pt}
\caption{
Tool-ON visual-input sensitivity on frozen \texttt{test\_public}.
$\Delta$L3 denotes normal-MRI minus no-image accuracy, so positive values
indicate higher accuracy with the MRI present. Confidence intervals are
subject-cluster bootstrap intervals; $p$-values are from subject-level paired
sign-flip tests. EVA-Reason's previously completed no-image run is included
for reference.
}
\label{tab:noimage_toolon}
\begin{tabular}{lcccc}
\toprule
Model &
Overall MRI / no-img &
L3 MRI / no-img &
$\Delta$L3 [95\% CI] &
$p$ \\
\midrule
EVA-Reason          & 96.4 / 96.2 & 89.3 / 89.3 & 0.0 & -- \\
Claude Sonnet 5     & 93.6 / 94.8 & 80.0 / 84.4 & $-4.4$ [$-9.5,+0.4$] & 0.12 \\
Gemini 2.5 Pro      & 94.2 / 94.8 & 79.6 / 82.2 & $-2.7$ [$-7.2,+2.2$] & 0.34 \\
GPT-5.5             & 94.1 / 93.9 & 79.1 / 78.7 & $+0.4$ [$-3.8,+4.6$] & 1.00 \\
Claude Sonnet 4.6   & 93.0 / 92.8 & 75.6 / 74.2 & $+1.3$ [$-3.8,+6.3$] & 0.74 \\
Gemini 2.5 Flash    & 88.1 / 88.6 & 61.8 / 63.1 & $-1.3$ [$-6.2,+3.3$] & 0.71 \\
Claude Opus 5       & 75.4 / 15.2 & 43.1 / 6.7  & $+36.4$ [$+29.6,+43.1$] & $<0.0001$ \\
Llama-4 Maverick    & 73.7 / 72.7 & 32.4 / 24.9 & $+7.6$ [$+0.9,+13.8$] & 0.041 \\
MedGemma-4B-IT      & 42.7 / 42.1 & 31.6 / 24.9 & $+6.7$ [$+0.4,+13.4$] & 0.056 \\
GPT-4o              & 72.9 / 78.0 & 24.9 / 38.7 & $-13.8$ [$-19.4,-8.3$] & $<0.0001$ \\
\bottomrule
\end{tabular}
\end{table*}

Claude Opus~5 is a protocol-compliance exception in the no-image Tool-ON
condition. Without image content, it produces a parseable final answer on 177/939 items
(18.8\%); 761 episodes terminate under the unproductive-turn rule after
repeated parse failures, and one reaches the turn cap. Its large accuracy
decrease is therefore interpreted as output-format collapse rather than
evidence of visual dependence.

The secondary Tool-OFF analysis provides a useful contrast
(Table~\ref{tab:noimage_tooloff}). Without access to quantitative tools,
removing the MRI substantially reduces L3 accuracy for several models,
including Gemini~2.5 Pro, Gemini~2.5 Flash, Claude Opus~5, and
MedGemma-4B-IT. Other models show smaller, null, or reversed effects. Notably, Claude
Sonnet~5 and GPT-5.5 achieve higher Tool-OFF L3 accuracy without the image
(49.3\% vs.\ 43.6\% and 59.1\% vs.\ 53.3\%, respectively), indicating
substantial reliance on question and context priors in direct-answer
evaluation rather than consistent visual read-out.
Thus, the rendered MRI can contribute predictive signal in direct-answer
evaluation, while its contribution is substantially diminished for the
strongest models once explicit quantitative evidence is available.

\begin{table*}[t]
\centering
\small
\setlength{\tabcolsep}{4pt}
\caption{
Tool-OFF visual-input sensitivity on frozen \texttt{test\_public}.
$\Delta$L3 denotes normal-MRI minus no-image accuracy. Confidence intervals
are subject-cluster bootstrap intervals and $p$-values are from subject-level
paired sign-flip tests.
}
\label{tab:noimage_tooloff}
\begin{tabular}{lcccc}
\toprule
Model &
Overall MRI / no-img &
L3 MRI / no-img &
$\Delta$L3 [95\% CI] &
$p$ \\
\midrule
Claude Sonnet 5     & 54.1 / 54.6 & 43.6 / 49.3 & $-5.8$ [$-11.3,-0.5$] & 0.058 \\
Gemini 2.5 Pro      & 56.1 / 54.0 & 56.0 / 44.0 & $+12.0$ [$+5.9,+18.0$] & 0.0008 \\
GPT-5.5             & 57.5 / 60.6 & 53.3 / 59.1 & $-5.8$ [$-11.0,-0.9$] & 0.040 \\
Claude Sonnet 4.6   & 51.8 / 55.3 & 55.1 / 50.7 & $+4.4$ [$+0.5,+8.4$] & 0.042 \\
Claude Opus 5       & 51.9 / 47.7 & 53.8 / 43.6 & $+10.2$ [$+2.9,+17.4$] & 0.006 \\
Gemini 2.5 Flash    & 57.2 / 52.5 & 56.4 / 47.1 & $+9.3$ [$+3.2,+15.6$] & 0.005 \\
GPT-4o              & 49.6 / 48.3 & 36.4 / 34.2 & $+2.2$ [$-2.9,+7.0$] & 0.51 \\
Llama-4 Maverick    & 46.8 / 48.7 & 36.9 / 37.3 & $-0.4$ [$-5.6,+4.7$] & 1.00 \\
MedGemma-4B-IT      & 51.9 / 47.5 & 40.9 / 28.0 & $+12.9$ [$+7.2,+18.2$] & 0.0001 \\
\bottomrule
\end{tabular}
\end{table*}
\subsection{Tool-Use Behavior}
\label{app:behavioral_results}

Table~\ref{tab:behavior} summarizes acquisition behavior over the
225 closed-form L3 episodes. Reach-sufficiency is evaluated on the
200 L3 items for which the frozen sufficiency audit defines a finite evidence
requirement.

\begin{table}[t]
\centering
\small
\caption{
Selected Tool-ON behavioral metrics on L3.
Answer rate is over the 225 L3 episodes; reach-sufficiency is over the
200 scorable L3 items.
}
\label{tab:behavior}
\begin{tabular}{lrrr}
\toprule
Model & Answer rate (L3, $n=225$) & Reach-suff. & Calls/ep. \\
\midrule
EVA-Reason          & 100.0 & 76/200 (38.0)  & 3.30 \\
Claude Sonnet 5     & 100.0 & 4/200 (2.0)    & 2.78 \\
Gemini 2.5 Pro      & 98.7  & 163/200 (81.5) & 5.04 \\
GPT-5.5             & 100.0 & 116/200 (58.0) & 3.80 \\
Claude Sonnet 4.6   & 100.0 & 62/200 (31.0)  & 3.61 \\
Gemini 2.5 Flash    & 94.7  & 147/200 (73.5) & 4.91 \\
Claude Opus 5       & 100.0 & 70/200 (35.0)  & 3.66 \\
Llama-4 Maverick    & 88.0  & 55/200 (27.5)  & 7.25 \\
MedGemma-4B-IT      & 96.0  & 0/200 (0.0)    & 1.57 \\
GPT-4o              & 48.0  & 62/200 (31.0)  & 4.56 \\
\bottomrule
\end{tabular}
\end{table}

EVA-Reason uses 3.30 tool calls per L3 episode and only 0.01 redundant calls
per episode. Across the 225 L3 episodes it produces 10 tool errors, zero
backend errors, and zero unproductive stops. GPT-5.5 uses 3.80 calls per
episode with zero redundant calls, 8 tool errors, zero backend errors, and
zero unproductive stops.

\begin{figure}[t]
    \centering
    \includegraphics[width=0.7\textwidth]{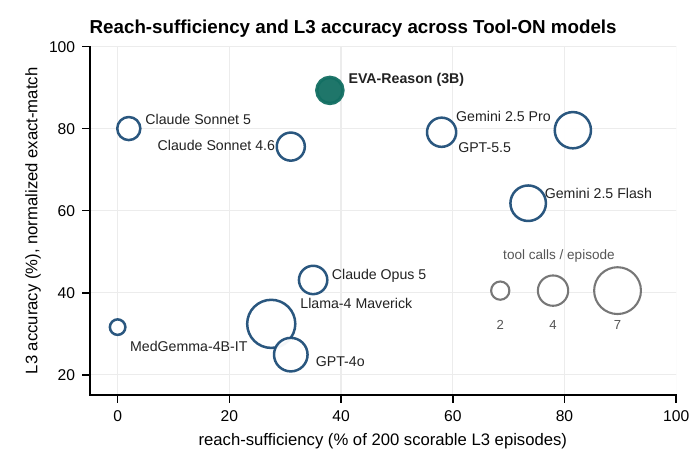}
\caption{
\textbf{Reach-sufficiency and L3 accuracy across Tool-ON models.}
Each point represents one Tool-ON model on frozen
\texttt{test\_public}. The horizontal axis shows reach-sufficiency over the
200 scorable L3 episodes, the vertical axis shows normalized exact-match
accuracy over all 225 L3 items, and marker area is proportional to mean tool
calls per episode. Reach-sufficiency is interpreted as a diagnostic of
explicit measurement coverage rather than a proxy for answer correctness.
}
    \label{fig:reach_accuracy}
\end{figure}

Figure~\ref{fig:reach_accuracy} visualizes the relationship between
reach-sufficiency and L3 accuracy across Tool-ON models.

\subsection{Inference Efficiency}
\label{app:inference_efficiency}

We additionally summarize inference efficiency on the 225 L3 episodes for EVA-Reason and the strongest frontier comparators. Model calls denote inference requests made during an episode, while tool calls denote quantitative-evidence requests. Observed model latency is the sum of per-call model latencies within an episode.

\begin{table}[t]
\centering
\small
\caption{
Inference efficiency on the 225 L3 episodes. EVA-Reason runs locally on a single NVIDIA L40S with serialized greedy decoding. API output-token counts are provider-reported; EVA-Reason output-token counts are re-tokenized offline from the frozen generated outputs using the same processor and chat template. Observed model latencies reflect provider/server conditions at the time of evaluation and are not compute-matched across systems. Gemini output excludes an additional 4,818 reasoning tokens per item on average.
}
\label{tab:inference_efficiency}
\begin{tabular}{lrrrr}
\toprule
Model & Model calls/item & Tool calls/item & Output tok./item & Observed model latency (s/item) \\
\midrule
EVA-Reason (3B, L40S) & 4.3 & 3.3 & 338 & 12.1 \\
Claude Sonnet 5       & 3.8 & 2.8 & 877 & 16.5 \\
Gemini 2.5 Pro        & 6.4 & 5.0 & 1,181 & 66.8 \\
GPT-5.5               & 4.8 & 3.8 & 1,198 & 25.3 \\
Claude Opus 5         & 4.7 & 3.7 & 1,106 & 25.4 \\
\bottomrule
\end{tabular}
\end{table}

\paragraph{Same-hardware timing of local controls.}
We timed EVA-Reason, Static Relevant-Evidence, and Full-Evidence with their frozen checkpoints on the same 225 L3 items, on one L40S, greedy decoding, batch size 1, three discarded warm-up items, one method on the GPU at a time; predictions were identical to the frozen ones. Model time is GPU generation only. The evidence layer reads precomputed measurements, so these timings exclude MRI segmentation.

\begin{table}[h]
\centering\small
\caption{Per-L3-item timing on one L40S (seconds).}
\label{tab:local_timing}
\resizebox{\linewidth}{!}{%
\begin{tabular}{lrrrrr}
\toprule
Method & Model calls & Output tok. & Model time (mean / median / p95) & Evidence + preproc. & Total \\
\midrule
EVA-Reason & 4.3 & 343 & 11.50 / 10.87 / 16.33 & 0.08 & 11.65 \\
Static Relevant-Evidence & 1 & 18 & 0.68 / 0.69 / 0.82 & 0.02 & 0.72 \\
Full-Evidence & 1 & 18 & 0.76 / 0.76 / 0.89 & 0.02 & 0.79 \\
\bottomrule
\end{tabular}}
\end{table}
\subsection{Held-Out Cohort Generalization}
\label{app:cohort_holdout}

We evaluate transfer to a cohort that is completely excluded
from training. All ABCD subjects are removed from the training supervision,
and the resulting model is evaluated only on held-out ABCD validation and
\texttt{test\_public} items.

The protocol-selected checkpoint is step 1280. On the 271 closed-form held-out
ABCD test items, it achieves 97.8\% overall accuracy; on the 62 L3 items, it
achieves 90.3\%. The standard EVA-Reason model trained with ABCD included
achieves 98.5\% overall and 93.5\% L3 accuracy on the same test subset.
On the 264 held-out ABCD validation items, the cohort-holdout model achieves
97.7\% overall and 90.7\% L3 accuracy, compared with 98.5\% and 96.3\% for
the standard model.

The cohort-holdout model produces a valid final answer for every held-out
ABCD L3 item and averages 3.6 tool calls per L3 episode. These results show
that excluding the entire ABCD cohort from training produces only a modest
reduction in held-out test performance.
\subsection{Failure Analysis of EVA-Reason on L3}
\label{app:failure_analysis}

EVA-Reason makes 24 errors among the 225 L3 items: 17 on Reasoning,
7 on Presence, and none on Anatomy. Twenty-one errors are multiple-choice and
three are Yes--No. All 24 episodes terminate with a valid \texttt{FINAL}
answer; there are no malformed or missing final answers and no
unproductive-stop failures. None of the errors occurs on an item whose gold
answer is a \emph{None} option.

Under the frozen sufficiency audit, evidence at the final answer is classified
as insufficient in 17 of the 24 errors, sufficient in 4, and unscorable in 3.
Across all sufficiency-scorable L3 episodes, 72/76 answers produced after
reaching audit sufficiency are correct (94.7\%), compared with 107/124
answers produced while the audit still considers the evidence insufficient
(86.3\%). Thus, reaching explicit audit sufficiency is associated with higher
accuracy, but most answers produced at insufficient states are nevertheless
correct. A separate Full-Evidence diagnostic classifies 13 errors as
acquisition/stopping failures, six as integration/final-answer failures, and
five as failures even with Full-Evidence. These categories are distinct from
audit sufficiency: the former asks whether omitted available evidence resolves
the item, whereas the latter measures coverage of the frozen measurable-concept
audit.

A post-hoc inspection of the trajectories shows a concentrated error pattern.
Fourteen of the 17 Reasoning errors exchange the ``within median range for all
structures'' option with an alternative containing a deviation in one or two
structures. Six of the seven Presence errors exchange ``below expected
hippocampal volume'' with ``ventricular enlargement.'' Because no failure
taxonomy was pre-registered, these patterns are descriptive rather than
confirmatory.

\subsection{Correct Answers Before Full Audit Sufficiency}
\label{app:correct_before_sufficiency}

Because the sufficiency audit measures complete coverage of predefined
measurable concepts rather than the minimum evidence needed to distinguish
among answer options, a correct answer can occur before $C(s)=1$. The
following test-set examples illustrate this distinction.

\textbf{Evidence-form mismatch.}
In one EVA-Reason L3 Reasoning item, the model acquired bilateral hippocampal
normative $z$-scores together with a ventricle-to-whole-brain ratio. The
ventricular concept nevertheless received zero audit credit because the
item's evidence role required normative $z$-scores. Thus, relevant
ventricular evidence was available to the model in a form not credited by
the audit.

\textbf{Partial coverage, decisive evidence.}
For an HCP-Development L3 Reasoning item asking
``Which description best matches the structural findings in this scan?'',
the answer options were: (i) below median volume with above median ventricle
ratio, (ii) above median ventricle-to-brain ratio, (iii) below median
hippocampal volume, and (iv) within median range for all structures.
EVA-Reason sequentially acquired normative $z$-scores for total gray matter
($-1.93$), the left lateral ventricle ($+1.42$), and the left and right
hippocampus ($-1.10$ and $-1.02$), then correctly selected option (i).
The final audit score was $C(s)=0.75$ because only one ventricular side had
been acquired. The unmeasured right lateral ventricle was available and had
$z=+1.15$, consistent with the evidence already obtained. The gold answer
was also not the training-template majority.

These examples illustrate that failure to reach full audit sufficiency can
reflect conservative coverage requirements rather than absence of usable
evidence; they do not imply that prior-based answering cannot occur.

\subsection{Three-Shot Tool-Use Sensitivity}
\label{app:fewshot}

We provide three complete TRAIN tool-use trajectories, one per L3 family,
shared across models and frozen before evaluation, with zero subject overlap
with \texttt{test\_public}. L3 accuracy changes from 80.0 to 86.7\% for
Sonnet~5 ($+6.7$, $p=0.013$), 79.1 to 86.2\% for GPT-5.5
($+7.1$, $p=0.018$), and 79.6 to 82.2\% for Gemini~2.5 Pro
($+2.7$, $p=0.38$). Reach-sufficiency rises from 2.0 to 74.5\% for
Sonnet~5 and from 58.0 to 86.0\% for GPT-5.5, while Gemini starts at
81.5\%. Relative to EVA-Reason (89.3\%), the unadjusted gaps are not significant for Sonnet~5 and GPT-5.5 ($p=0.42,0.30$) and nominally significant for Gemini ($p=0.026$); after Holm adjustment across the three comparisons, none is significant at 0.05.

\paragraph{Three-shot with option-prefix scoring.}
Scoring the stored three-shot predictions with the uniform option-prefix rule, so both changes apply together, gives 86.7\% for Sonnet~5, 86.2\% for GPT-5.5, and 82.2\% for Gemini~2.5 Pro; with demonstrations, the prefix rule changes no score for any model. EVA-Reason (89.3\%, zero-shot) is higher by $+2.7$ (unadjusted 95\% CI [$-2.8,+8.2$]), $+3.1$ ([$-2.0,+8.4$]), and $+7.1$ ([$+1.4,+12.8$]) points, with the same $p$-values as above.

\subsection{Additional Controls}
\label{app:rebuttal}

\paragraph{Second student backbone.}
We trained Direct-SFT, Static Relevant-Evidence, and EVA-Reason on Qwen3-VL-4B-Instruct under matched training protocols, data splits, LoRA settings, and TRAIN-only checkpoint selection, and evaluated each once on \texttt{test\_public}. The student-state, paired, and None-repair rows were reused from the Qwen2.5-VL run rather than regenerated on-policy.

\begin{table}[h]
\centering\small
\caption{Qwen3-VL-4B backbone, frozen \texttt{test\_public} (accuracy, \%).}
\label{tab:qwen3}
\begin{tabular}{lccccc}
\toprule
Model & Overall (939) & L3 (225) & L3 Anat. (57) & L3 Reason. (93) & L3 Pres. (75) \\
\midrule
Direct-SFT & 65.3 & 79.6 & 87.7 & 66.7 & 89.3 \\
Static Relevant-Evidence & 95.8 & 92.4 & 98.2 & 83.9 & 98.7 \\
EVA-Reason & 96.5 & 89.8 & 91.2 & 88.2 & 90.7 \\
EVA-Reason, Qwen2.5-VL-3B & 96.4 & 89.3 & 100.0 & 81.7 & 90.7 \\
\bottomrule
\end{tabular}
\end{table}

EVA-Reason exceeded Direct-SFT by 10.2 L3 points (95\% subject-cluster CI [$+4.8,+16.4$], Holm-adjusted $p=0.001$; Reasoning $+21.5$). Against Static Relevant-Evidence, neither the L3 difference ($-2.7$, CI [$-6.9,+1.4$], $p=0.32$) nor the overall difference ($+0.6$, CI [$-0.8,+2.1$], $p=0.48$) is significant; the overall edge seen on Qwen2.5-VL-3B ($+1.8$, $p=0.036$) does not replicate on this backbone.

\paragraph{Question forms absent from training.}
We constructed three L3 question forms that do not occur in TRAIN (no TRAIN item shares their template), answerable through the existing \texttt{normative\_zscore} tool, on held-out \texttt{test\_public} subjects: normative typicality (which structure's volume is closest to its normative expectation; $n=51$), out-of-range counting (how many of four bilateral hippocampal and ventricular measurements fall outside the normative range; $n=53$), and comparative deviation (whether the hippocampi or the lateral ventricles deviate more; $n=60$). Although the original NeuroQA questions already involve normative deviations, the new forms require different operations on the evidence: typicality selects the smallest rather than the largest deviation; counting produces an integer from four bilateral measurements; and comparative deviation contrasts two bilateral groups rather than single structures. Gold is derived deterministically from the calibrated age- and sex-adjusted normative $z$-scores with exactly one correct option per item, whereas the original benchmark uses cohort-level rules on FreeSurfer measurements. Margins keep items away from decision boundaries: for typicality and comparative deviation, the winning $|z|$ differs from the runner-up by at least 0.5; for counting, no $|z|$ lies within 0.3 of the 1.96 threshold. The 164-item set was frozen before any model was run. The frozen EVA-Reason and Direct-SFT checkpoints were evaluated once each.

\begin{table}[h]
\centering\small
\caption{Accuracy (\%) on question forms absent from training.}
\label{tab:unseen_forms}
\begin{tabular}{lcccc}
\toprule
Form & $n$ & Majority & Direct-SFT & EVA-Reason \\
\midrule
Normative typicality & 51 & 58.8 & 11.8 & 49.0 \\
Out-of-range counting & 53 & 56.6 & 54.7 & 77.4 \\
Comparative deviation & 60 & 50.0 & 50.0 & 85.0 \\
All three forms & 164 & 54.9 & 39.6 & 71.3 \\
\bottomrule
\end{tabular}
\end{table}

EVA-Reason exceeded Direct-SFT by 31.7 points (95\% subject-cluster CI [$+23.9,+40.0$], $p<0.001$); Direct-SFT predicts the same answer for every item of a form. On a validation-subject replicate (179 items), EVA-Reason reached 40.0 / 77.8 / 96.7\% (70.4\% overall).

\paragraph{Option-order perturbation.}
We re-ordered the options of all 199 L3 multiple-choice items with a deterministic derangement so that the gold position changes on every item; the manifest was hashed before evaluation. EVA-Reason's accuracy was 89.4\% on the original and 89.9\% on the perturbed items ($+0.5$, 95\% CI [$-4.4,+5.4$]).

\end{document}